%% file: aistats_main.tex
\documentclass[twoside]{article}

\usepackage[preprint]{aistats2027}
\usepackage{caption,subcaption}

\usepackage[round]{natbib}

\input{sections/00_packages}
\input{sections/00_math_commands}
\input{sections/00_commands}

\begin{document}

%

%
\runningauthor{Sabanayagam, Yong, Wijesinghe, Ong, Kandanaarachchi}

\twocolumn[

\aistatstitle{Low Frequencies Are the Key: Spectral Graphon Estimation}

\aistatsauthor{Mahalakshmi Sabanayagam \And Suk Yee Yong \And Asiri Wijesinghe}
\aistatsaddress{ Australian Institute for Machine Learning, \\ Adelaide University \And  CSIRO \And  CSIRO} 

\aistatsauthor{Cheng Soon Ong \And Sevvandi Kandanaarachchi}
\aistatsaddress{Australian National University, CSIRO \And  CSIRO} 

]

\begin{abstract}

  Graphon estimation from multiple observed graphs is challenging due to varying graph sizes and lack of node correspondence. We propose \textbf{Spectral Graphon Estimation}, motivated by a simple principle: under a suitable node ordering, low frequencies model observed graphs well. We use the discrete Fourier transform (DFT) and discrete cosine transform (DCT) to obtain a common spectral representation, enabling graphs of different sizes to be compared without resizing or establishing node correspondence. We infer graph specific node orderings by optimizing spectral roughness and coefficient coherence across graphs, thereby favoring representations that are individually low frequency and mutually aligned. We further extend the strategy to graph classification. Illustrative experiments across monotonic and non-monotonic graphons demonstrate improved estimation, scalability, and performance.
\end{abstract}

\input{sections/01_intro}
\input{sections/02_prelims}

\input{sections/04_method}
\input{sections/05_exp}
\input{sections/06_conclusion}

\subsection*{AI use statement}


In this work, we used generative AI tools for editing and polishing text, improving readability, and assisting with code development. The scientific ideas, methodology, analysis, experimental design, and conclusions presented in this paper are entirely the authors' own. All AI-assisted content, including text and code, was carefully reviewed, verified, and modified where necessary by the authors, who take full responsibility for the content of this manuscript.

\bibliography{ref}
\clearpage

\appendix
\thispagestyle{empty}

\onecolumn

\input{sections/appendix_corrected}
\input{sections/appendix_exp}

\end{document}

%% file: sections/00_packages.tex
\usepackage{graphicx} 
\usepackage{natbib}
\usepackage{subcaption}
\usepackage{xcolor}
\usepackage{hyperref}
\hypersetup{bookmarksdepth=subsubsection}

\usepackage{algorithm}
\usepackage{algpseudocode}
\usepackage{thmtools}
\usepackage{thm-restate}

\usepackage{url}
\usepackage{paralist}
\usepackage{amsthm}
\usepackage{amsmath,amsfonts,bm}

\usepackage{cleveref}
\usepackage{comment}
\usepackage{todonotes}
\usepackage{placeins}
\usepackage{tcolorbox}
\usepackage{multirow}
\usepackage{booktabs}
\usepackage{wrapfig}
\usepackage{rotating}   
\usepackage[table]{xcolor} 
\usepackage{pifont} 

%% file: sections/00_math_commands.tex
\DeclareMathAlphabet{\mathsfit}{\encodingdefault}{\sfdefault}{m}{sl}
\SetMathAlphabet{\mathsfit}{bold}{\encodingdefault}{\sfdefault}{bx}{n}

\usepackage{amsfonts}
\usepackage{amsmath,bm}

\theoremstyle{plain}
\newtheorem{theorem}{Theorem}[section]

\newtheorem{lemma}[theorem]{Lemma}

\theoremstyle{definition}

\usepackage{mathrsfs}

\newcommand{\lp}{\left(}
\newcommand{\rp}{\right)}



%% file: sections/00_commands.tex
\definecolor{darkblue}{RGB}{0,0,139} %

\newcommand{\cmark}{\ding{51}}%
\newcommand{\xmark}{\ding{55}}%

\definecolor{applegreen}{rgb}{0.01, 0.75, 0.24}
\definecolor{brightmaroon}{rgb}{0.66, 0.13, 0.24}
\definecolor{warningyellow}{rgb}{0.86, 0.56, 0.14} 
\definecolor{skyblue}{rgb}{0.15, 0.4, 0.91} 

%% file: sections/01_intro.tex
\section{Introduction}
\label{sec:intro}

Graphons offer a mathematical representation for modelling large graphs, and have become increasingly useful in machine learning for generating and learning from graphs.
A fundamental problem is to estimate the underlying graphon from observed graphs.
Classical methods largely consider a single observed graph~\citep{chan2014consistent,chatterjee2015matrix}.
In many applications, however, multiple graphs arise naturally, potentially providing substantially more information about the shared latent structure.
Exploiting this information is surprisingly difficult because the graphs may differ in size, their node labels are arbitrary, and their vertices do not correspond.

The central difficulty is therefore that of \emph{alignment}.
For a single graph, it is sufficient to recover a representative of the underlying graphon up to its inherent node relabelling ambiguity.
With multiple independently labelled graphs, their representations must additionally be placed in compatible coordinate systems before information can be aggregated.
Recent work has studied this multiple graph setting~\citep{xia2023ignr,pmlr-v258-azizpour25a,sogan2026lowcomplexity}.
Existing approaches typically establish correspondence through optimal transport or exploit graphon classes for which ordering is easier to recover. For example, monotonic graphons can often be ordered using node degrees.
Such assumptions, however, exclude many common non-monotonic graphons, including the examples studied by \citet{janson2020graphon}, while explicit alignment through optimal transport becomes computationally expensive as graph sizes increase.

\begin{figure*}[t!]
    \centering
    \includegraphics[width=\linewidth]{ 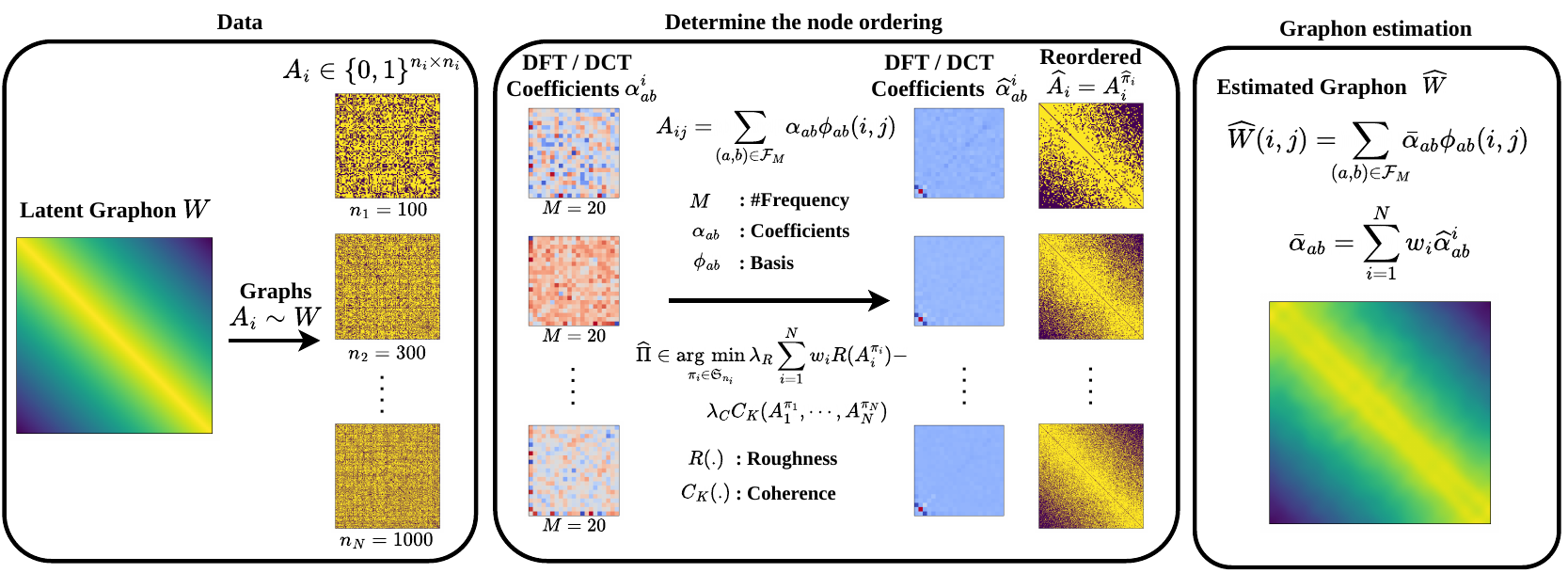}
    \caption{\textbf{Overview of the spectral graphon estimator.} Graphs of possibly different sizes are independently reordered so that their spectral representations are smooth within each graph and coherent across graphs. Applying a DFT or DCT with $M$ frequencies maps each reordered adjacency matrix to a common $M^2$ coefficient space. The aligned coefficients are averaged across graphs and transformed back to obtain the graphon estimate.} 
    \label{fig:intro_sketch}
    \vspace{-0.2cm}
\end{figure*}

This motivates a different question: rather than explicitly matching vertices across graphs, can a suitable ordering be identified by the representation it induces?
Our key observation is that many structured graphons are spectrally simple.
Under an appropriate node ordering, most of their energy is concentrated in low-frequency components, whereas an arbitrary ordering disperses this structure across the spectrum.
This suggests using spectral simplicity itself as a criterion for recovering the latent ordering.
Moreover, graphs generated from the same graphon should exhibit similar low-frequency representations once appropriately ordered.
Thus, in the multiple graph setting, agreement of spectral coefficients provides an additional signal for aligning independently labelled graphs.
Building on these observations, we develop \textbf{Spectral Graphon Estimation}, with variants based on the discrete Fourier transform (DFT) and discrete cosine transform (DCT).  Both methods are designed to apply to a broad class of graphons while producing node orderings that are consistent with the underlying graphon. 
For each observed graph, we seek an ordering that concentrates the energy in low-frequency components directly captured by our normalized spectral roughness definition. We further exploit the coherence of the low-frequency components across graphs, which is analogous to maximizing a signal-to-noise ratio, to jointly infer node orderings. 
The resulting representations live in a common low dimensional spectral space even when the original graphs have different sizes.
Their aligned coefficients can therefore be aggregated directly and transformed back to obtain the graphon estimate.
Our main contributions are: 

    $\mathbf{(1)}$ We introduce DFT and DCT based spectral estimators for graphons observed through single or multiple graphs of potentially different sizes. For multiple graphs, we jointly exploit low spectral roughness and high coherence across graphs to infer compatible node orderings without requiring explicit vertex correspondence. \Cref{fig:intro_sketch} shows the overview of our estimator.

    $\mathbf{(2)}$ We establish theoretical guarantees showing that graphon-consistent node orderings concentrate more energy in the low-frequency spectrum than random orderings, and by relating coherence across graphs to agreement of their spectral representations, providing a principled basis for spectral node alignment.
    
    $\mathbf{(3)}$ Through extensive experiments, we demonstrate that the proposed methods achieve performance comparable to existing approaches on monotonic graphons while significantly improving estimation accuracy on non-monotonic graphons. We further show the utility of the resulting estimates for graph classification. 

%% file: sections/02_prelims.tex
\section{Preliminaries and Motivation}
\label{sec:prelims}
A graphon is a random graph model that is a symmetric measurable function $W:[0,1]^2\to[0,1]$ \citep{aldous1981representations,diaconis2008graph}.
Given a graphon $W$, a graph $G_n\sim\mathbb{G}(n,W)$ with $n$ nodes is generated by first sampling latent positions $U_1,\ldots,U_n\overset{\mathrm{iid}}{\sim}\mathrm{Unif}[0,1]$ and then sampling, 
\begin{align*}
 A_{ij}\mid U_1,\ldots,\!U_n
\stackrel{\mathrm{ind.}}{\sim}
\operatorname{Bernoulli}\!\left(W(U_i,U_j)\right), \!1\!\leq\! i\!<\!j\!\leq\! n,
\end{align*}
with $A_{ji}=A_{ij}$ 
conditionally independently. When nodes are labeled in increasing order of $U_i$, the probability matrix $P_{ij}=W(U_i,U_j)$ is a discretization of $W$, but this latent order is not observed. 
Every measure preserving bijection $\varphi:[0,1]\to[0,1]$ gives an equivalent graphon $W^\varphi(x,y)=W(\varphi(x),\varphi(y))$.
Graphons are therefore identifiable only up to weak isomorphism, or equivalently up to zero cut distance \citep{borgs2010moments,lovasz2012large}. 

\begin{table*}[t!]
    \centering
    \resizebox{\linewidth}{!}{
    \begin{tabular}{lcll}
    \toprule
         & \textbf{Multiple graphs} & \textbf{Approach} &  \textbf{Assumption}  \\
    \midrule   
      \cite{wolfe2013nonparametric}  & \xmark  & SBM + maximum likelihood &  Hölder   continuity \\
      \cite{airoldi2013stochastic} & \cmark (same nodes) & SBM approximation & Piecewise Lipschitz \\
      \cite{chan2014consistent} & \xmark & Histogram approximation & Degree monotonicity \\
      \cite{chatterjee2015matrix} & \xmark & Singular value thresholding & - \\
      \cite{gao2015rate} & \xmark & SBM + least squares estimation & H\"older smoothness \\
      \cite{klopp2017oracle} & \xmark & SBM approximation & H\"older contuinity + sparse \\
      \cite{zhang2017estimating} & \xmark & Neighborhood smoothing & Piecewise Lipschitz \\ 
      \cite{sischka2022based} & \xmark & Spine-based approach & Lipschitz continuity \\
        \cite{klopp2025low}  & \xmark & Singular value thresholding & Spectral regularity  \\
      \cite{fan2025lowrank}  & \xmark & Low rank interpolation &  Low rank additive \\ 
      \midrule
      \cite{xia2023ignr} & \cmark & Neural network (NN) method & - \\
      \cite{pmlr-v258-azizpour25a} &  \cmark & Neural network method & Lipschitz continuity \\
      \cite{ramezanpour2025a} & \cmark & Moments + Neural networks  & NN approximation   \\
    
      \cite{qiao2025unveiling} & \cmark & Quantum method & Continuity \\ 
      \cite{sogan2026lowcomplexity} &  \cmark & Histogram approximation  & Degree monotonicity \\
      \rowcolor{lightgray} \textbf{Ours} & \cmark & Spectral method & Spectral regularity \\
      \bottomrule
    \end{tabular}
    }
    \caption{Positioning our spectral graphon estimation method in the existing literature.}
    \label{tab:relatedWork}
\end{table*}

Consequently, earlier work focused on estimating a graphon from a single graph \citep{chan2014consistent, gao2015rate, klopp2017oracle}. The multi-graph setting poses additional challenges, primarily because the node orderings of different graphs must be aligned with the graphon's latent ordering. Yet, when this alignment is achieved, incorporating multiple graphs can lead to markedly improved estimation accuracy.

The goal is thus to select a representative of the latent coordinate system rather than recover a unique true ordering.
Given $N$ unordered graphs with adjacency matrices $A_1,\ldots,A_N$, possibly of different sizes $n_1,\ldots,n_N$, the aim is to 
estimate a common representative of the graphon equivalence class using the  chosen latent coordinate system.
While prior work either imposes monotonicity to overcome the non-identifiability issue \citep{sogan2026lowcomplexity,chan2014consistent} or relies on computationally expensive optimal transport \citep{xia2023ignr,qiao2025unveiling}, we instead exploit a \emph{weaker spectral regularity} condition: we assume that the graphon admits a representative whose energy is concentrated in a low dimensional spectral subspace. This spectral compressibility encompasses globally smooth graphons as well as piecewise smooth and block structured graphons, albeit with different rates of spectral decay.

\vspace{-0.2cm}
\paragraph{Related work.}

Graphon estimation from a single graph has largely evolved along two directions: stochastic block model (SBM)-based methods and the sorting-and-smoothing approach of \cite{chan2014consistent}. SBM-based methods are underpinned by the weak regularity lemma of \cite{frieze1999quick}, itself inspired by Szemerédi's regularity lemma. The weak regularity lemma states that a graphon can be approximated arbitrarily well in the cut norm by a step function, providing the theoretical foundation for SBM-based graphon approximations. The second direction originates from \cite{chan2014consistent}, who restricted attention to monotonic graphons to address the graphon non-identifiability problem. \Cref{tab:relatedWork} summarizes a range of graphon estimation methods. Some early approaches, such as \cite{chatterjee2015matrix}, were originally developed for matrix estimation and later adapted to the graphon setting. Most existing methods focus on graphon estimation from a single graph. Among the earlier works that consider multiple graphs, \cite{airoldi2013stochastic} assume a common node labeling across all graph samples, thereby avoiding the node correspondence problem. 

As shown in Table \ref{tab:relatedWork}, graphon estimation from multiple graphs has attracted increasing attention in recent years. A central challenge in this setting is establishing node correspondences across graphs. \cite{xia2023ignr} address this challenge using Gromov-Wasserstein distance, an optimal transport framework for node alignment. Similarly, \cite{qiao2025unveiling} employ Gromov-Wasserstein alignment within their quantum graphon neural representation framework. In contrast, \cite{pmlr-v258-azizpour25a} use a graph neural network together with an implicit neural representation (INR) to learn node correspondences across multiple graphs. Rather than explicitly aligning nodes, \cite{ramezanpour2025a} estimate graphons using motif densities, including edge, triangle, and higher-order motif densities, to train an INR. Since graphons are characterized by an infinite collection of motif densities, practical implementations necessarily rely on a finite set of motifs and therefore provide an approximation to the underlying graphon. Nevertheless, such approximations can be effective when informative motif densities are selected. Finally, \cite{sogan2026lowcomplexity} extend the histogram estimator of \cite{chan2014consistent} to the multiple-graph setting by considering a merged adjacency matrix. As in \cite{chan2014consistent}, they focus on strictly monotonic graphons.

Table \ref{tab:relatedWork} also highlights that most methods impose some form of regularity assumption on the graphon. Such assumptions are essential for making graphon estimation well posed and for defining the class of graphons under consideration. Different assumptions, however, lead to different trade-offs between modelling flexibility, identifiability, and computational tractability.















\begin{figure*}[t]
    \centering
    \includegraphics[width=0.85\linewidth]{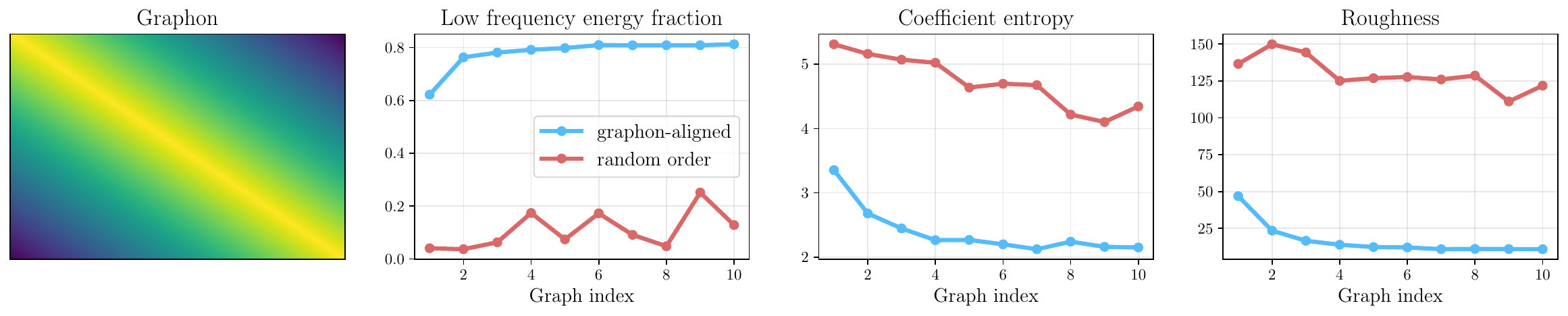}
    \vspace{-0.1cm}
    \caption{Comparison of graphon-aligned and randomly ordered node representations across $10$ graphs sampled from the graphon shown, evaluated using different spectral metrics based on DFT. Graphon-aligned orderings exhibit substantially greater cross graph coherence ($0.95$) than random orderings ($0.11$).}
    \label{fig:motivation}
    \vspace{-0.15cm}
\end{figure*}

 \subsection{Motivation}
%
The graphons we consider generally exhibit visually distinguishable patterns. In particular, they are either smooth across the entire unit square or smooth over most regions, as is the case for stochastic block model graphons. We leverage this observation to derive an ordering of the nodes in a graph. By representing the graphon as a linear combination of Fourier or cosine basis functions defined on the unit square, we have easy access to smoothness properties of the graphon.  

In our setting, the DFT or DCT maps a signal from the spatial domain to the frequency domain. For example, consider the Fourier basis function $\cos(2\pi m x) + \cos(2\pi m y)$, where $m$ is a positive integer. Larger values of $m$ correspond to high-frequency components, while smaller values correspond to low-frequency components. 
The energy of a component is defined as the square of its corresponding coefficient. By arranging the coefficients according to increasing values of $m$, we can examine how they vary across frequencies. The entropy of the coefficient vector is high when the coefficients are distributed randomly and low when they exhibit an underlying pattern. Furthermore, a graphon with a highly irregular or discontinuous surface will have lower smoothness, which can be quantified using the energies of the Fourier components. We use these quantities to highlight the differences between graphon-aligned and random node orderings.

Across graphons, we observe that the low-frequency components dominate in their spectral representation. That is, the coefficients associated with low-frequency basis functions tend to have larger magnitudes than those associated with high-frequency. 
Figure \ref{fig:motivation} illustrates this across multiple graphs sampled from the graphon (left plot): First, when the graph nodes are ordered in accordance with the underlying graphon, a larger proportion of the total energy is concentrated in the low-frequency components than under a random ordering. Second, the entropy of the Fourier coefficients is lower for a graphon-aligned ordering than for a random ordering, indicating a more structured spectral representation. Third, we find that graphon-aligned orderings consistently yield lower roughness than random node orderings. The roughness measure is detailed in \Cref{sec:graphon_estimation_short}.
These observations are consistent across graphons, including the unconventional graphon proposed by \cite{janson2020graphon} (see \Cref{app:exp}).

%% file: sections/04_method.tex
\section{Spectral Graphon Estimation}
\label{sec:graphon_estimation_short}

\paragraph{Notation.} 
For a matrix $M$, we denote its $(i,j)$th entry by $M_{ij}$.
We use $\|\cdot\|_F$ for the Frobenius norm of a matrix and $\|\cdot\|_2$ for the Euclidean norm of a vector.
The Frobenius inner product is denoted by
$\langle M,N\rangle_F=\operatorname{tr}(M^\ast N)$, where $(\cdot)^\ast$ denotes the conjugate transpose.
We write $\overline{z}$ for the complex conjugate of $z$.
Let $\mathfrak S_n$ denote the set of permutations of $\{1,\ldots,n\}$.
For $\pi\in \mathfrak S_n$, let $P_\pi$ denote its permutation matrix, and write
$A^\pi:=P_\pi A P_\pi^\top$
for the simultaneous row and column reordering of $A$ according to $\pi$.
We use $\mathbf{1}$ for the all-ones vector and $I_n$ for the $n\times n$ identity matrix. 
We use $\mathbb{E}$ and $\mathbb{P}$ for expectation and probability, respectively.

Let $A\in\mathbb{R}^{n\times n}$ be an adjacency matrix under a chosen node ordering.
We consider spectral representations of $A$ that admit the expansion
\begin{equation}
A_{ij}
=
\sum_{(a,b)\in(\mathcal I_n)^2}
\alpha_{ab}(A)
\phi_{ab}(i,j), \label{eq:adj_spectral}
\end{equation}
where $\mathcal{I}_n$, $\alpha_{ab}(A)$ and $\phi_{ab}(i,j)$ are the frequency domain, coefficients, and basis functions, respectively.
In our work, we focus on two spectral representations, the two dimensional discrete Fourier transform and the two dimensional discrete cosine transform, denoted by $\mathcal{T}\in\{\mathrm{DFT},\mathrm{DCT}\}$ \citep{cooley1965algorithm,ahmed1974discrete}.
For the DFT, the centered frequency index set and basis functions are
$$
\mathcal I_n^{\mathrm{DFT}}
=
\left\{
-\left\lfloor\frac{n}{2}\right\rfloor,
\ldots,
\left\lceil\frac{n}{2}\right\rceil-1
\right\}, \lfloor.\rfloor \text{ is floor, } \lceil. \rceil \text{ is ceil,}
$$
$$
\phi_{ab}^{\mathrm{DFT}}(i,j)
=
\exp\left(
\frac{2\pi\mathrm{i}}{n}(ai+bj)
\right).
$$
For the DCT, define
$
\mathcal I_n^{\mathrm{DCT}}
=
\{0,\ldots,n-1\},
$
and let $\gamma_a = 1$ for $a=0$ and $\gamma_a=\sqrt{2}$ for $a>0$. 
The corresponding two dimensional cosine basis is
$$
\phi_{ab}^{\mathrm{DCT}}(i,j)
=
\gamma_a\gamma_b
\cos\left(
\frac{\pi a(i+\frac12)}{n}
\right)
\cos\left(
\frac{\pi b(j+\frac12)}{n}
\right).
$$
Both bases are orthonormal under the normalized Frobenius inner product, thus admitting the representation in \Cref{eq:adj_spectral} with
$$
\alpha_{ab}(A)
=
\frac{1}{n^2}
\sum_{i,j=0}^{n-1}
A_{ij}
\overline{
\phi_{ab}(i,j)
}.
$$
We suppress the superscript $\mathcal T$ in $\alpha$ and $\phi$ for ease of exposition, and it is clear from context.
For the DCT, the basis is real and the complex conjugation can be omitted.
The DFT represents the matrix using periodic basis functions, whereas the DCT corresponds to an even reflected extension at the boundaries.
Since we consider $N$ graphs of potentially different sizes $n_1, \ldots, n_N$, we retain a common frequency set $\mathcal F_M$. For DFT, $\mathcal F_M^{\mathrm{DFT}}=\{-M,\ldots,M\}^2$, with $2M+1\leq \min_i n_i$.
For the DCT, $\mathcal F_M^{\mathrm{DCT}}=\{0,\ldots,M\}^2$, with $M\leq \min_i n_i-1$. The corresponding transform is denoted by $\mathcal{T}_M$.
Let $\mathcal F_M^\circ=\mathcal F_M\setminus\{(0,0)\}$. From now on, all the definitions use this frequency set $\mathcal{F}_M$.

%
The normalized energy carried by component $(a,b)$ is
$$
E_{ab}(A)
=
\frac{1}{n^2}
\left\|
\alpha_{ab}(A)
\phi_{ab}
\right\|_F^2
=
\left|
\alpha_{ab}(A)
\right|^2.
$$
Since $\phi_{00}(i,j)=1$ for both transforms,
$
\alpha_{00}(A)
=
\frac{1}{n^2}
\sum_{i,j=0}^{n-1}
A_{ij}
$
records the average edge density and is invariant under node permutations.
We therefore define the total nonconstant spectral energy as
$
E_{\mathrm{nc}}(A)
=
\sum_{\substack{
(a,b)\neq(0,0)
}}
E_{ab}(A) = \frac{1}{n^2}\|A\|_F^2 - |\alpha_{00}(A)|^2. 
$

We assume that the graphon equivalence class contains a representative with low spectral roughness in the chosen basis and that $E_{\mathrm{nc}}(A)>0$.
For both transforms, define the frequency radius
$
r(a,b)
=
\sqrt{a^2+b^2}.
$
We define the \emph{normalized spectral roughness} of $A$ as
\[
R(A)
:=
\frac{
\sum_{(a,b)\in \mathcal{F}_M^\circ}
r(a,b)^2 E_{ab}(A)
}{
E_{\mathrm{nc}}(A)
}.
\]
This quantity measures how rapidly the spectral representation varies in the retained frequency coefficients: 
energy at frequency $(a,b)$ is penalized proportionally to its squared frequency $a^2+b^2$, so higher-frequency
variation incurs larger roughness.
The numerator is proportional to the Dirichlet energy of the corresponding spectral interpolant and the denominator is proportional to the nonconstant $L_2$ energy, as discussed in \Cref{app:roughness}. 
Accordingly, a smaller $R(A)$ corresponds to a spectrally smoother representation, while a larger value indicates that a greater proportion of the signal energy is carried by rapidly varying modes in the frequency set $\mathcal{F}_M$.
Note that this interpretation is on the retained frequency set $\mathcal{F}_M$, not the complete noisy adjacency matrix.
In particular, smoothness of the population graphon does not imply bounded full spectral roughness of an observed adjacency matrix.

For a frequency budget $K \leq M$, define the non-constant low frequency set
$
\Omega_{K,M}
=
\left\{
(a,b)\in \mathcal F_M^\circ : 0<r(a,b)\le K
\right\}.
$
The low frequency energy fraction is
$$
F_{K,M}(A)
:=
\frac{
\sum_{(a,b)\in\Omega_{K,M}}
E_{ab}(A)
}{
E_{\mathrm{nc}}(A)
}.
$$
While $R(A)$ weights the retained spectrum according to frequency, $F_{K,M}(A)$ measures the fraction of nonconstant spectral energy contained in a fixed low frequency region.
The latter is used only for the theoretical analysis connecting low spectral roughness to low frequency concentration.

Finally, consider $N$ unordered graphs $A_1,\ldots,A_N$, where the graphs may have different sizes $n_1,\ldots,n_N$. Let $w_i$ be the weight for graph $i$, $\alpha^i_{ab}=\alpha_{ab}(A_i)$ be the coefficient of graph $i$, and choose $M$ such that $2M+1 \leq \min_i n_i$ for DFT and $M \leq \min_i n_i -1$ for DCT, and $K \leq M$ so all graphs share the frequency set $\Omega_{K,M}$.
Their low frequency coefficient coherence is 
\begin{equation}
C_K(A_1,\ldots,A_N)
:=
\frac{
\sum_{(a,b)\in\Omega_{K,M}}
\left|
\sum_{i=1}^N w_i
\alpha^i_{ab}
\right|^2
}{
\sum_{(a,b)\in\Omega_{K,M}}
\sum_{i=1}^N w_i
\left|\alpha^i_{ab}\right|^2
}.
\label{eq:coherence}
\end{equation}
A large coherence value indicates that the graphs have similar low frequency amplitudes and phases. This coupling is important since smoothness alone can leave equivalent reflections or phase choices in the graphon without locking in a single function $W(x,y)$ for all graphs. 
Thus, coherence encourages the graphs to use compatible latent coordinate systems, allowing their spectral coefficients to be meaningfully averaged during graphon reconstruction.
The usefulness of low frequency concentration is formalized below. 


\begin{lemma}[Separation from a uniformly random ordering] 
\label[lemma]{lem:random_order}
 For a graph with $n$ nodes and adjacency matrix $A$, 
 fix the spectral transform $\mathcal{T} \in \{\mathrm{DFT}, \mathrm{DCT}\}$, and a frequency threshold $K \leq M$ that does not depend on $n$.  
 Suppose the total nonconstant energy $E_{\mathrm{nc}}(A) > 0$.
 Let $\mathfrak S_n$ be the set of all possible node orderings and $\mathcal{A}_n\subseteq\mathfrak{S}_n$ be the admissible latent orderings
 for a graphon family.
If there exists $c_K>0$, independent of $n$, such that
$\inf_{\pi\in\mathcal{A}_n} F_{K,M}(A^\pi) \geq c_K, $
then, for a uniformly random $\Gamma\in\mathfrak{S}_n$, as $n \to \infty$,
$\mathbb{P}\!\left[F_{K,M}(A^\Gamma) < \inf_{\pi\in\mathcal{A}_n} F_{K,M}(A^\pi) \right] \longrightarrow 1. $
\end{lemma}
For fixed $K$, a uniformly random permutation $\Gamma$ spreads the nonconstant energy over a growing number of modes,  giving $F_{K,M}(A^\Gamma)\to0$ as $n \to \infty$ in probability, whereas an admissible smooth ordering retains nonvanishing low frequency energy in the first $K$ modes. 
Although reconstruction retains frequencies only up to $M$, $F_{K,M}$ is exact for $K\leq M$ since every coefficient in the numerator is in the retained set $\mathcal{F}_M$ and the denominator $E_{\mathrm{nc}}(A)$ requires no other spectral coefficients except $\alpha_{00}$. Consequently, truncating the reconstruction does not alter the separation statement.
The following result connects this separation criterion to the smoothness criterion $R(A)$. 
\begin{theorem}[$R(A)$ controls low frequency concentration] \label{thm:roughness_controls_low_frequency} 
Let $E_{\mathrm{nc}}(A)>0$, $0<K\leq M$ and $\tau(A) = \dfrac{\sum_{(a,b) \not\in \mathcal{F}_M} E_{ab}(A) }{E_{\mathrm{nc}}(A)}$. 
Then, for every permutation $\pi\in\mathfrak S_n$,
 $F_{K,M}(A^\pi) \ge  1- \tau(A^\pi) - \dfrac{R(A^\pi)}{K^{2}}. $
For $0 \leq \epsilon<1$ and $0 \leq \rho<K^{2}(1-\epsilon)$, define the roughness sublevel set 
$\mathcal A_n(\rho, \epsilon)=\{\pi\in\mathfrak S_n:R(A^\pi)\le\rho, \tau(A^\pi) \leq \epsilon \}. $
When $\mathcal A_n(\rho, \epsilon)$ is nonempty, 
$$\inf_{\pi\in\mathcal A_n(\rho,\epsilon)}F_{K,M}(A^\pi) \ge 1- \epsilon -\frac\rho{K^{2}} =:c_K>0.$$ 
Thus, for fixed $K, \rho, \epsilon$, \Cref{lem:random_order} applies to $\mathcal A_n(\rho, \epsilon)$ for all sufficiently large $n$. 
Moreover, every 
$\widetilde\pi \in\operatorname*{arg\,min}_{\pi\in\mathfrak S_n, \tau(A^\pi)\leq \epsilon}R(A^\pi)$ belongs to $\mathcal A_n(\rho, \epsilon)$. 
\end{theorem} 
\Cref{thm:roughness_controls_low_frequency} gives a sufficient condition for low frequency concentration when both retained roughness and omitted energy are controlled.
A small retained roughness value alone is insufficient because substantial energy may lie outside $\mathcal F_M$.
When the resulting admissible sets are nonempty with a uniform positive concentration bound, \Cref{lem:random_order} separates them from a uniformly random ordering.


\begin{algorithm}[t!]
\caption{\textsc{SpectralGraphon}: Spectral graphon estimation from graphs of varying sizes}
\label{alg:spectral_graphon}
\begin{algorithmic}[1]
\Require Graphs $\{A_i\}_{i=1}^N$, $A_i\in\{0,1\}^{n_i\times n_i}$, transform $\mathcal{T}\in\{\mathrm{DFT},\mathrm{DCT}\}$, maximum frequency $M$, low-frequency radius $K$, roughness weight $\lambda_R$, coherence weight $\lambda_C$, maximum outer iterations $T$, maximum greedy steps $S$, tolerance $\varepsilon>0$.

\State Compute graph weights
$
w_i
\propto
\sqrt{n_i(n_i-1)/2}.
$

\For{$i=1,\ldots,N$}
    \State Generate an initialization set $\mathcal P_i$ using ordering of degree, adjacency spectrum, Fiedler's vector, farthest-neighbourhood and their reversals.
    \For{$\pi\in\mathcal P_i$}
        \State $B_i \gets P_\pi A_iP_\pi^\top$, $\quad z_i(\pi)\gets\mathcal T_M(B_i)$. 
        \State Compute $R(B_i)$ using $z_i(\pi)$. 
    \EndFor
\EndFor

\State Let $i^\star\gets\arg\max_i w_i$ be the reference graph.
\State Choose its smoothest candidate as initial template 
$$
\pi_{i^\star}
\gets
\arg\min_{\pi\in\mathcal P_{i^\star}}
R(A_{i^\star}^\pi), \qquad
\tau
\gets
z_{i^\star}(\pi_{i^\star}).
$$

\For{$i=1,\ldots,N$}
    \State Select the candidate most compatible with the reference template
    $$
    \pi_i
    \gets
    \arg\min_{\pi\in\mathcal P_i}
    \left[
    \lambda_R R(A_i^\pi)
    -
    \lambda_C
    \frac{
    \langle z_{i}(\pi),\tau\rangle
    }{
    \|z_{i}(\pi)\|_2\|\tau\|_2+\epsilon
    }
    \right].
    $$
\EndFor

\For{$t=1,\ldots,T$}
    \State Update the template
    $
    \tau
    \gets
    \sum_{i=1}^N
    w_i z_{i}(\pi_i).
    $

    \State $J_{\mathrm{old}}\gets J(\pi_1,\ldots,\pi_N)$ in \Cref{eq:ordering_objective}.

    \For{$i=1,\ldots,N$}
        \State Greedily refine $\pi_i$ using Algorithm~\ref{alg:greedy_refine}.
    \EndFor

    \State $J_{\mathrm{new}}\gets J(\pi_1,\ldots,\pi_N)$ in \Cref{eq:ordering_objective}.

    \If{$J_{\mathrm{old}}-J_{\mathrm{new}}\leq\varepsilon$}
        \textbf{break}
    \EndIf
\EndFor

\For{$i=1,\ldots,N$}
    \State Reorder graph
    $
    \widehat A_i
    \gets
    P_{\pi_i}A_iP_{\pi_i}^{\top}.
    $
    \State Compute coefficients
    $
    \widehat\alpha^{\,i}
    \gets
    \mathcal T_M(\widehat A_i).
    $
\EndFor

\State Compute 
$
\overline\alpha
=
\sum_{i=1}^N
w_i\widehat\alpha^{\,i}.
$

\State Estimate graphon
$
\widehat W(i,j)
=
\displaystyle\sum_{(a,b) \in \mathcal{F}_M} \overline\alpha_{ab} \phi_{ab}(i,j).
$

\State \Return $\widehat W$.
\end{algorithmic}
\end{algorithm} 

\paragraph{Graphon estimation.} For $N$ graphs, we estimate the orderings $\widehat{{\Pi}} = [\pi_1, \ldots, \pi_N]$ jointly through
\begin{align}
 &\widehat{{\Pi}} \in \operatorname*{arg\,min}_{\pi_i\in\mathfrak{S}_{n_i}} \,\,
  J(\pi_1,\ldots,\pi_N), \text{ where } \nonumber \\
 &J({\Pi})=\lambda_R \!\sum_{i=1}^N \! w_i
 R(A_i^{\pi_i}) \!-\! \lambda_C C_K( A_1^{\pi_1}\!,\! \ldots\!,\!A_N^{\pi_N}),
 \label{eq:ordering_objective}
\end{align}
where $\lambda_R$ and $\lambda_C$ are nonnegative. Thus, minimizing the summation favors a small gradient through 
normalized spectral roughness, therefore high smoothness (supported by \Cref{thm:roughness_controls_low_frequency}), while maximizing coherence favors a mutually aligned representation. 
Unlike empirical degree sorting based estimators \citep{chan2014consistent,sogan2026lowcomplexity}, the criterion does not require a monotone degree function. It only requires that some representation have a compact, smooth spectral description.
 After estimating the permutations $\widehat{{\Pi}}$, to estimate the graphon, compute the aligned coefficients
$\widehat{\alpha}^i_{ab}=\alpha_{ab}(A_i^{\widehat{\pi}_i})$ and average them 
as 
$
 \overline{\alpha}_{ab} =
 \sum_{i=1}^N w_i \widehat{\alpha}^i_{ab}.
 $
 The truncated graphon estimate is then 
$
 \widehat W(i,j) =
 \sum_{(a,b) \in \mathcal{F}_M} \overline{\alpha}_{ab} \phi_{ab}(i,j).
$
 The final estimate takes the real part, restores symmetry, and projects pointwise onto $[0,1]$.


\paragraph{Algorithm.}

\begin{algorithm}[t!]
\caption{\textsc{GreedyRefine}: Greedy spectral permutation refinement}
\label{alg:greedy_refine}
\begin{algorithmic}[1]
\Require Graph $A_i$, current permutations $\Pi$ with selected one $\pi_i$, transform $\mathcal T$, max frequency $M$, radius $K$, $\lambda_R,\lambda_C$, maximum steps $S$, tolerance $\varepsilon$.

\State $\pi\gets\pi_i$, $J_{\mathrm{cur}}\gets J(\pi_1,\ldots,\pi,\ldots,\pi_N)$.

\For{$s=1,\ldots,S$}
    \State Construct a candidate neighbourhood $\mathcal N(\pi)$ consisting of selected
    node swaps,
    contiguous segment reversals,
    and node insertion moves.

    \For{$\pi'\in\mathcal N(\pi)$}
        \State $B'_i \gets P_{\pi'}A_iP_{\pi'}^\top$, \quad $z_i(\pi')\gets\mathcal T_M(B'_i)$.
        \State Evaluate
        $
        J(\pi_1,\ldots,\pi',\ldots,\pi_N).
        $
    \EndFor

    \State Choose the best candidate $\hfill$ 
    $
    \pi^\star
    \gets
    \arg\min_{\pi'\in\mathcal N(\pi)}
    J(\pi_1,\ldots,\pi',\ldots,\pi_N).
    $

    \State $J^\star\gets J(\pi_1,\ldots,\pi^\star,\ldots,\pi_N)$.

    \If{$J_{\mathrm{cur}}-J^\star\leq\varepsilon$}
        \textbf{break}
    \EndIf

    \State $\pi\gets\pi^\star$, $J_{\mathrm{cur}}\gets J^\star$.
\EndFor

\State \Return $\pi$
\end{algorithmic}
\end{algorithm}

\Cref{alg:spectral_graphon,alg:greedy_refine} approximately minimize our objective \Cref{eq:ordering_objective} using multiple initializations and a bounded local search. 
No guarantee of global optimality is assumed.
We implement DFT using the fast Fourier transform (FFT).
In both FFT and DCT cases, the coefficients are norm-weighted before computing roughness and coherence so that squared coefficient magnitude corresponds to the energy of the associated basis component. We assign weights $w_i$ to each graph based on the number of nodes. 
Detailed discussion of the algorithm is in \Cref{app:algorithm}.

\vspace{-0.3cm}
\paragraph{Parameters and stopping.}
The number of retained frequency $M$ and low-frequency threshold $K$ are used 
in roughness $R(A)$ and cross-graph coherence $C_K(A_1, \ldots, A_N)$.
The parameters $\lambda_R,\lambda_C>0$ control the trade-off between individual spectral smoothness and cross-graph alignment.
The outer iteration limit $T$ bounds the number of template updates, and $S$ bounds the number of greedy permutation updates performed for each graph.
The optimization terminates early when the reduction in the joint objective between two consecutive outer iterations is at most $\varepsilon$.
The greedy refinement of an individual graph terminates when no candidate move decreases the objective by more than $\varepsilon$, or after $S$ updates.
The frequency $M$ is chosen to be valid for the smallest graph, so that the coefficient representations have the same dimension.

\vspace{-0.3cm}
\paragraph{Computational complexity.} 
The computational cost is dominated by the spectral transforms used to evaluate candidate orderings. A two dimensional FFT or DCT of an $n_i\times n_i$ graph requires $\mathcal O(n_i^2\log n_i)$ time, while operating on the retained spectral representation costs only $\mathcal O(M^2)$ for $M\ll n_i$. If $C_i$ initialization candidates and at most $L_i$ greedy moves are evaluated for graph $i$, the total optimization cost over $T$ outer iterations and $S$ refinement steps is
$
\mathcal{O}\left(
\sum_{i=1}^N C_i n_i^2\log n_i
+
TS\sum_{i=1}^N L_i n_i^2\log n_i
\right).
$
With bounded candidate and move budgets, the method scales nearly quadratically in graph size up to the logarithmic transform factor, while the final coefficient averaging costs only $\mathcal{O}(NM^2)$.

%% file: sections/05_exp.tex
\vspace{-0.1cm}
\section{Experimental Results}
\label{sec:results}
\vspace{-0.1cm}
We first evaluate the proposed spectral estimators on a range of monotonic and non-monotonic graphons (\Cref{tab:graphons}). 
For each graphon, we generate graphs with $n\in\{100,200,\ldots,900\}$ nodes and repeat each configuration over 10 independent trials. 
Our primary metric is mean squared error after allowing simultaneous reversal of the two latent axes, denoted by $\mathrm{MSE}_{\mathrm{sym}}$.
This metric measures agreement with the specified reference representation while allowing the ambiguity between increasing and decreasing latent order.
It does not optimize over arbitrary measure preserving transformations and therefore is not a distance between graphon equivalence classes.
We report the mean and standard deviation across trials.
Absolute Pearson correlation and full implementation details are given in \Cref{app:exp}.

We compare DFT with low-pass filter smoothing and DCT with representative recent graphon estimation methods, including Implicit Graphon Neural Representation \citep[IGNR;][]{xia2023ignr}, Scalable Implicit Graphon Learning \citep[SIGL;][]{pmlr-v258-azizpour25a}, and Joint Graph Sorting \citep[JGS;][]{sogan2026lowcomplexity} along with its smoothed variant JGS-smooth, which applies total variation denoising to the graphon estimated by JGS.
We use the default settings reported for the baseline methods and fixed hyperparameters for our methods across all graphons and graph sizes. 

\begin{table*}[t!]
\centering\small
  \caption{\textbf{Comparison of DCT and DFT graphon estimators} against NN based (IGNR and SIGL) and sort-and-smooth based (JGS and JGS-smooth) methods across graphons defined in \Cref{tab:graphons}.  Symmetric mean squared error (MSE$_{\mathrm{sym}}$) reported over 10 independent runs.
  Lower values are better. Best results are in bold.}
  \label{tab:ce_mse_sym}
  \vspace{-0.1cm}
  \begin{tabular}{clcccccc}
  \toprule
  & \textbf{ID} & \textbf{IGNR} & \textbf{SIGL} & \textbf{JGS} & \textbf{JGS-smooth} & \textbf{DCT} & \textbf{DFT} \\
  \midrule
  \multirow{9}{*}{\begin{sideways}Monotone\end{sideways}} & 1 & $0.0549 \pm 0.02$ & $0.0017 \pm 0.00$ & $\bm{0.0001 \pm 0.00}$ & $\bm{0.0001 \pm 0.00}$ & $\bm{0.0001 \pm 0.00}$ & $\bm{0.0001 \pm 0.00}$ \\
  & 2 & $0.0235 \pm 0.01$ & $0.0014 \pm 0.00$ & $\bm{0.0001 \pm 0.00}$ & $\bm{0.0001 \pm 0.00}$ & $0.0002 \pm 0.00$ & $\bm{0.0001 \pm 0.00}$ \\
  & 3 & $0.0521 \pm 0.02$ & $0.0026 \pm 0.00$ & $\bm{0.0001 \pm 0.00}$ & $\bm{0.0001 \pm 0.00}$ & $0.0002 \pm 0.00$ & $\bm{0.0001 \pm 0.00}$ \\
  & 4 & $0.0498 \pm 0.02$ & $0.0027 \pm 0.00$ & $\bm{0.0001 \pm 0.00}$ & $\bm{0.0001 \pm 0.00}$ & $0.0002 \pm 0.00$ & $\bm{0.0001 \pm 0.00}$ \\
  & 5 & $0.0285 \pm 0.01$ & $0.0045 \pm 0.00$ & $\bm{0.0001 \pm 0.00}$ & $\bm{0.0001 \pm 0.00}$ & $0.0002 \pm 0.00$ & $\bm{0.0001 \pm 0.00}$ \\
  & 6 & $0.0144 \pm 0.01$ & $0.0035 \pm 0.00$ & $\bm{0.0001 \pm 0.00}$ & $\bm{0.0001 \pm 0.00}$ & $0.0003 \pm 0.00$ & $\bm{0.0001 \pm 0.00}$ \\
  & 7 & $0.0204 \pm 0.01$ & $0.0031 \pm 0.00$ & $0.0003 \pm 0.00$ & $\bm{0.0002 \pm 0.00}$ & $0.0004 \pm 0.00$ & $\bm{0.0002 \pm 0.00}$ \\
  & 8 & $0.0235 \pm 0.01$ & $0.0019 \pm 0.00$ & $\bm{0.0001 \pm 0.00}$ & $\bm{0.0001 \pm 0.00}$ & $0.0002 \pm 0.00$ & $\bm{0.0001 \pm 0.00}$ \\
  & 9 & $0.0317 \pm 0.01$ & $0.0017 \pm 0.00$ & $0.0002 \pm 0.00$ & $0.0002 \pm 0.00$ & $0.0003 \pm 0.00$ & $\bm{0.0001 \pm 0.00}$ \\
  \midrule
  \multirow{6}{*}{\begin{sideways}Non-Monotone\end{sideways}} & 0 & $0.0765 \pm 0.04$ & $0.0384 \pm 0.00$ & $0.0740 \pm 0.00$ & $0.0741 \pm 0.00$ & $0.0363 \pm 0.00$ & $\bm{0.0344 \pm 0.00}$ \\
  & 10 & $0.0689 \pm 0.03$ & $0.0270 \pm 0.02$ & $0.0450 \pm 0.00$ & $0.0453 \pm 0.00$ & $0.0018 \pm 0.00$ & $\bm{0.0017 \pm 0.00}$ \\
  & 11 & $0.0720 \pm 0.03$ & $0.0523 \pm 0.00$ & $0.0451 \pm 0.00$ & $0.0453 \pm 0.00$ & $0.0004 \pm 0.00$ & $\bm{0.0003 \pm 0.00}$ \\
  & 12 & $0.1928 \pm 0.07$ & $0.1006 \pm 0.11$ & $0.0052 \pm 0.00$ & $0.0051 \pm 0.00$ & $\bm{0.0037 \pm 0.00}$ & $0.0262 \pm 0.07$ \\
  & 13 & $0.2562 \pm 0.09$ & $\bm{0.0096 \pm 0.00}$ & $0.0724 \pm 0.02$ & $0.0719 \pm 0.02$ & $0.0108 \pm 0.00$ & $0.0123 \pm 0.00$ \\
  & 14 & $0.1326 \pm 0.02$ & $0.0382 \pm 0.03$ & $0.0192 \pm 0.00$ & $0.0194 \pm 0.00$ & $\bm{0.0138 \pm 0.00}$ & $0.0155 \pm 0.00$ \\
  \bottomrule
  \end{tabular}
  \vspace{-0.1cm}
\end{table*}
\begin{figure*}[h!]
    \centering
   {\includegraphics[width=\linewidth]{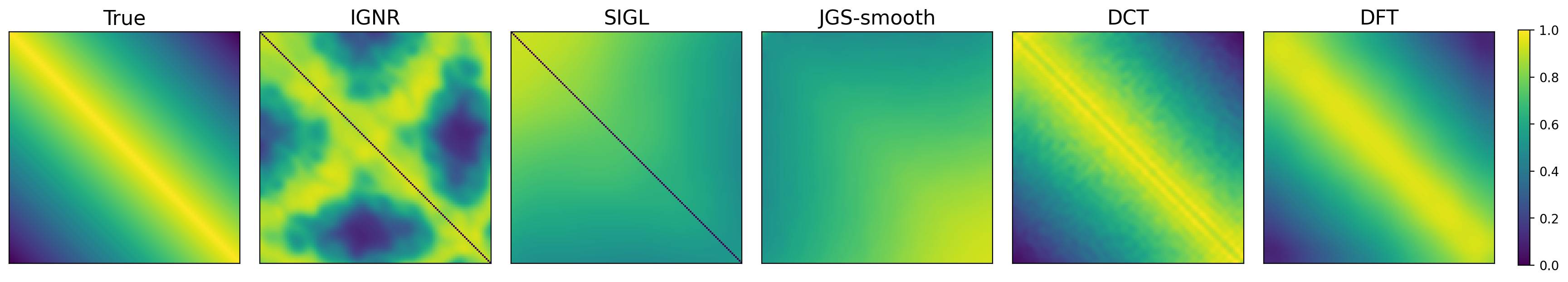}}
  \vspace{-0.4cm}
    \caption{\textbf{True vs estimated graphons} for graphon ID 11 ($W(x,y)=1-|x-y|$) using different methods.}
    \label{fig:graphon_11}
  \vspace{-0.2cm}
\end{figure*}

As reported in \Cref{tab:ce_mse_sym}, DCT and DFT perform comparably to JGS on monotone graphons, while showing the clearest improvements on the distance based (ID 10, 11) and block model (ID 12--14) graphons. 
These results indicate that the spectral estimators remain competitive on examples for which degree based ordering is effective, while being especially effective for recovering non-monotonic graphon structure. 
The representative estimates in \Cref{fig:graphon_11} further illustrate this behavior. Additional quantitative results and visualizations are provided in \Cref{app:exp}.


\begin{table}[h]
\centering
\vspace{-0.1cm}
\caption{\textbf{Graph classification} accuracy over 5 runs.}
\resizebox{\linewidth}{!}{%
\begin{tabular}{lccc}
  \toprule
  \textbf{Method} & \textbf{IMDB-B} & \textbf{IMDB-M} & \textbf{COLLAB} \\
  \midrule
  vanilla & $0.771 \pm 0.07$ & $0.609 \pm 0.03$ & $0.804 \pm 0.01$\\
  IGNR & $0.803 \pm 0.04$ & $0.619 \pm 0.09$ & $0.785 \pm 0.01$ \\
  SIGL & $0.797 \pm 0.06$ & $0.614 \pm 0.04$ & $0.808 \pm 0.01$ \\
  JGS & $0.791 \pm 0.06$ & $0.614 \pm 0.08$ & $0.785 \pm 0.00$ \\
  JGS-smooth & $0.753 \pm 0.05$ & $0.595 \pm 0.06$ & $0.795 \pm 0.01$ \\ \midrule
  DFT (ours) & $\bm{0.815 \pm 0.02}$ & $\bm{0.638 \pm 0.07}$ & $0.804 \pm 0.02$ \\
  DCT (ours) & $0.809 \pm 0.04$ & $0.629 \pm 0.03$ & $\bf{0.810 \pm 0.01}$ \\
  \bottomrule
  \end{tabular}
  }
  \vspace{-0.5cm}
  \label{tab:graph_cls}
\end{table}

We evaluate graph classification performance on IMDB-Binary,  IMDB-Multi, COLLAB and REDDIT-BINARY datasets \citep{morris2020tudataset} using a Graph Isomorphism Network (GIN) classifier \citep{xu2019powerful} trained on augmentations generated by the estimated graphons 
by each method. Results in \Cref{tab:graph_cls,tab:redditb} show improved performance with DFT and DCT. These results suggest that the estimated graphons can provide useful augmentation, but the reported summaries do not establish statistically significant improvements.
A limitation of our spectral methods on small datasets like IMDB-B is the need to satisfy the sampling constraint $2M+1 \le n$ for DFT and $M \le n-1$, where $n$ is the minimum graph size. 
So, we considered graphs with at least $20$ nodes (\Cref{app:exp}).

Different evaluation metrics can favor different estimators, 
as shown in \Cref{tab:metric_mismatch} and \Cref{app:metrics_mismatch}. For graphon ID 0, the reported Gromov-Wasserstein error (GW) ranks IGNR first whereas Pearson correlation and symmetry MSE rank it last and favor DFT.
The heatmaps reveal repeated oscillatory bands in the IGNR estimate (\Cref{fig:g0_metrics}), suggesting that a favorable GW error need not imply faithful reconstruction.
Since visual differences can also arise from graphon nonidentifiability, these comparisons distinguish agreement with a reference representation from recovery of its equivalence class and suggest combining multiple metrics can lead to a more informative evaluation.

\begin{table}[t]
\centering
\vspace{-0.1cm}
\caption{{Interpreting different evaluation metrics.}}
\resizebox{0.7\linewidth}{!}{%
\begin{tabular}{lccc}
  \toprule
  \textbf{Metric} & \textbf{Pearson} $\uparrow$ & \textbf{GW} $\downarrow$ & \textbf{MSE} $\downarrow$ \\
  \midrule
  IGNR & \textcolor{brightmaroon}{$\bm{0.1415$}} & \textcolor{applegreen}{$\bm{0.0994}$} & \textcolor{brightmaroon}{$\bm{0.1585$}} \\
  SIGL & $0.7772$ & $0.2235$ & $0.0372$ \\
  JGS & $0.5185$ & \textcolor{brightmaroon}{$\bm{0.2576}$} & $0.0720$ \\
  DFT & \textcolor{applegreen}{$\bm{0.7977}$} & $0.1887$ & \textcolor{applegreen}{$\bm{0.0343}$} \\
  DCT & $0.7823$ & $0.1915$ & ${0.0362}$ \\  
  \bottomrule
  \end{tabular}
  }
  \vspace{-0.4cm}
  \label{tab:metric_mismatch}
\end{table}

%% file: sections/06_conclusion.tex
\section{Conclusion} \label{sec:conclusion}



We present two spectral methods for estimating graphons from single and multiple graphs using DFT and DCT. The methods refine node orderings by greedily minimizing roughness and maximizing coherence, enabling estimation beyond degree based ordering. The results demonstrate improved estimation on several nonmonotone graphons while remaining competitive on monotone examples. The limitations in \Cref{sec:AppendixLimitations} highlight the diversity of structures that remain challenging and motivate the development and evaluation of graphon estimation methods on a broader range of graphon classes.


%% file: sections/appendix_corrected.tex
\section{Notation}
\label{app:notation}
For a matrix $M$, we denote its $(i,j)$th entry by $M_{ij}$.
We use $\|\cdot\|_F$ for the Frobenius norm of a matrix and $\|\cdot\|_2$ for the Euclidean norm of a vector.
The Frobenius inner product is denoted by
$\langle M,N\rangle_F=\operatorname{tr}(M^\ast N)$, where $(\cdot)^\ast$ denotes the conjugate transpose.
We write $\overline{z}$ for the complex conjugate of $z$.
Let $\mathfrak S_n$ denote the set of permutations of $\{1,\ldots,n\}$.
For $\pi\in \mathfrak S_n$, let $P_\pi$ denote its permutation matrix, and write
$A^\pi:=P_\pi A P_\pi^\top$
for the simultaneous row and column reordering of $A$ according to $\pi$.
We use $\mathbf{1}$ for the all-ones vector and $I_n$ for the $n\times n$ identity matrix. 
We use $\mathbb{E}$ and $\mathbb{P}$ for expectation and probability, respectively.
We use $\mathcal{O}(.), \Theta(.)$ for the asymptotic order notation. 


\section{Roughness and its connection to Dirichlet energy}
\label{app:roughness}
Consider our definition of normalized spectral roughness of $A$ defined over the entire spectrum, that is, 
\[
R(A)
:=
\frac{
\sum_{(a,b)\in \mathcal{I}_n\setminus\{(0,0)\}}
r(a,b)^2 E_{ab}(A)
}{
E_{\mathrm{nc}}(A)
}.
\]

For the DFT, this definition is directly related to the homogeneous $H^1$ seminorm.
If $f_A^{\mathrm{DFT}}$ denotes the periodic Fourier interpolant associated with the coefficients of $A$, Parseval's identity
and Fourier differentiation give
\[
\|\nabla f_A^{\mathrm{DFT}}\|_{L^2}^2
=
4\pi^2
\sum_{(a,b)\neq(0,0)}
(a^2+b^2)E_{ab}^{\mathrm{DFT}}(A),
\]
which is the standard Fourier characterization of the homogeneous $H^1$ seminorm
\cite[Eq.~1.3]{benyi2013sobolev}.
Since
$
\|f_A^{\mathrm{DFT}}-\overline{f_A^{\mathrm{DFT}}}\|_{L^2}^2
=
E_{\mathrm{nc}}^{\mathrm{DFT}}(A),
$
we have
\[
R^{\mathrm{DFT}}(A)
=
\frac{1}{4\pi^2}
\frac{
\|\nabla f_A^{\mathrm{DFT}}\|_{L^2}^2
}{
\|f_A^{\mathrm{DFT}}-\overline{f_A^{\mathrm{DFT}}}\|_{L^2}^2
}.
\]

The DCT admits the analogous interpretation on a nonperiodic interval.
The cosine functions $\cos(\pi a x)$ are eigenfunctions of the Neumann Laplacian with eigenvalues
$\pi^2a^2$, and tensorization on the unit square gives eigenvalues
$\pi^2(a^2+b^2)$
\cite[Eqs.~3.1--3.2]{grebenkov2013geometrical}.
Consequently,
\[
\|\nabla f_A^{\mathrm{DCT}}\|_{L^2}^2
=
\pi^2
\sum_{(a,b)\neq(0,0)}
(a^2+b^2)E_{ab}^{\mathrm{DCT}}(A),
\]
and hence
\[
R^{\mathrm{DCT}}(A)
=
\frac{1}{\pi^2}
\frac{
\|\nabla f_A^{\mathrm{DCT}}\|_{L^2}^2
}{
\|f_A^{\mathrm{DCT}}-\overline{f_A^{\mathrm{DCT}}}\|_{L^2}^2
}.
\]

Thus, for both transforms, $R^\mathcal{T}(A)$ is, up to a transform-dependent constant, the Dirichlet energy of the
spectral interpolant normalized by its nonconstant $L^2$ energy.
This normalization is analogous to the Laplacian Rayleigh quotient
\cite[Eq.~2.2]{grebenkov2013geometrical}.
Accordingly, a smaller $R^\mathcal{T}(A)$ corresponds to a spectrally smoother representation, while a larger value
indicates that a greater proportion of the signal energy is carried by rapidly varying modes.

\section{Proof of Lemma \ref{lem:random_order}}
\label{app:proof_low_freq}
The goal of \Cref{lem:random_order} is to compare the low frequency Fourier energy of a uniformly random node ordering with the low frequency energy retained by a category compatible ordering.
Throughout, we assume $n\geq 4$. 
We first state \Cref{lem:exp_energy} helpful in proving \Cref{lem:random_order} in the following.

\begin{lemma}[Expected low frequency energy fraction under random permutations]
\label[lemma]{lem:exp_energy}
Let $A\in\mathbb R^{n\times n}$ be symmetric and satisfy
$E_{\mathrm{nc}}(A)>0$.
Suppose $0<K\leq M$ and the retained frequencies are supported by the chosen transform $\mathcal{T}$.
For a uniformly random permutation $\Gamma\in \mathfrak S_n$, the expected low frequency energy fraction 
$$
\mathbb E_\Gamma [F_{K,M}(A^\Gamma)]
\leq
\frac{d_K}{n-1},
$$
where $d_K=2 K$ for DFT and
$d_K= K$ for DCT.
\end{lemma}

\begin{lemma}[Restating \Cref{lem:random_order}: Separation from a uniformly random ordering] 
 For a graph with $n$ nodes and adjacency matrix $A$, 
 fix the spectral transform $\mathcal{T} \in \{\mathrm{DFT}, \mathrm{DCT}\}$, and a frequency threshold $K \leq M$ that does not depend on $n$.  
 Suppose the total nonconstant energy $E_{\mathrm{nc}}(A) > 0$.
 Let $\mathfrak S_n$ be the set of all possible node orderings and $\mathcal{A}_n\subseteq\mathfrak{S}_n$ be the admissible latent orderings
 for a graphon family.
If there exists $c_K>0$, independent of $n$, such that
$$\inf_{\pi\in\mathcal{A}_n} F_{K,M}(A^\pi) \geq c_K, $$
then, for a uniformly random $\Gamma\in\mathfrak{S}_n$, as $n \to \infty$,
$$\mathbb{P}\!\left[F_{K,M}(A^\Gamma) < \inf_{\pi\in\mathcal{A}_n} F_{K,M}(A^\pi) \right] \longrightarrow 1. $$
\end{lemma}

\begin{proof}
By assumption,
$
\inf_{\pi\in\mathcal A_n}F_{K,M}(A^\pi)\geq c_K>0.
$
Therefore,
$$
\begin{aligned}
\mathbb P_\Gamma\left[
F_{K,M}(A^\Gamma)
\geq
\inf_{\pi\in\mathcal A_n}F_{K,M}(A^\pi)
\right]
&\leq
\mathbb P_\Gamma[F_{K,M}(A^\Gamma)\geq c_K]\\
&\leq
\frac{\mathbb E_\Gamma F_{K,M}(A^\Gamma)}{c_K} \qquad ; \text{Markov's inequality}\\
&\leq
\frac{d_K}{c_K(n-1)} = \mathcal{O} \lp \frac{K}{n} \rp.
\end{aligned}
$$
For fixed $K$ and $c_K$, the final expression converges to zero as $n\to \infty$ proving \Cref{lem:random_order}.
\end{proof}

The conclusion here is probabilistic. It states that one uniformly random ordering has a smaller low frequency fraction than every admissible ordering with probability tending to one. It does not state that every permutation in $\mathfrak S_n$ has smaller low frequency fraction.

\subsection{Proof of \Cref{lem:exp_energy}.} 
To prove this lemma, we need the following general result on the permutation averaging of real symmetric matrix.

\begin{lemma}[Permutation averaging of real symmetric matrix]
    For any real symmetric matrix $Z$, permutation averaging gives
$$
\mathbb E_\Gamma[P_\Gamma ZP_\Gamma^\top]
=
(e^\top Ze)P_0
+
\frac{\operatorname{tr}(Z)-e^\top Ze}{n-1}(I-P_0).
$$
\label[lemma]{lem:perm_avg}
\end{lemma}
\begin{proof}
    For a fixed real symmetric matrix $Z$, let's define
$
T=\mathbb E_\Gamma[P_\Gamma ZP_\Gamma^\top].
$
For any fixed permutation matrix $R$,
$
RTR^\top
=
\mathbb E_\Gamma[(RP_\Gamma)Z(RP_\Gamma)^\top].
$
Because $\Gamma$ is uniform, $RP_\Gamma$ is also uniformly distributed over permutation matrices. Thus
$
RTR^\top=T.
$
This invariance forces all diagonal entries of $T$ to be equal. Indeed, any index can be mapped to any other index by a permutation. It also forces all off diagonal entries to be equal, because any ordered pair of distinct indices can be mapped to any other such pair.
Since $J=nP_0$, this can be expressed uniquely as
\[
T=aP_0+b(I-P_0).
\]
To identify $a$, use $P_0e=e$ and $(I-P_0)e=0$, and we get
$
a=e^\top Te.
$
Moreover,
\[
\begin{aligned}
e^\top Te
&=
\mathbb E_\Gamma[e^\top P_\Gamma ZP_\Gamma^\top e]\\
&=e^\top Ze.
\end{aligned}
\]
Therefore
$a=e^\top Ze.$
To identify $b$, take traces:
$
\operatorname{tr}(T)
=
a\operatorname{tr}(P_0)
+b\operatorname{tr}(I-P_0)
=
a+b(n-1).
$

Conjugation by a permutation preserves the trace:
$
\operatorname{tr}(T)
=
\mathbb E_\Gamma\operatorname{tr}(P_\Gamma ZP_\Gamma^\top)
=
\operatorname{tr}(Z).
$

Thus
$
b=\dfrac{\operatorname{tr}(Z)-e^\top Ze}{n-1}.
$
We obtain
\[
\mathbb E_\Gamma[P_\Gamma ZP_\Gamma^\top]
=
(e^\top Ze)P_0
+
\frac{\operatorname{tr}(Z)-e^\top Ze}{n-1}(I-P_0).
\]
\end{proof}

\paragraph{Proof of \Cref{lem:exp_energy}.} Now, let's prove the original \Cref{lem:exp_energy}.
\begin{proof}
Let
$
X=A-\alpha_{00}(A)J, \,\,
J = \mathbf 1 \mathbf 1^\top,  \,\,
e=n^{-1/2}\mathbf 1, \,\,
P_0=ee^\top.
$
Note that $P_0^\top = P_0$ and $P_0^2 = ee^\top ee^\top = P_0$. Thus, $P_0$ is the orthogonal projection onto the constant vectors. Also, $\alpha_{00}(A) = \dfrac{1}{n^2} \sum_{i,j}A_{ij}$. It is the mean.
Then
\begin{align*}
    \sum_{i,j} X_{ij} &= \sum_{i,j} A_{ij} - n^2 \alpha_{00}(A) \\
    &= \sum_{i,j} A_{ij} - \sum_{i,j} A_{ij} \\
    &= 0 \quad ; \text{ since } \alpha_{00}(A) = \frac{1}{n^2} \sum_{i,j} A_{ij}
\end{align*}
From $e$ and above, centering gives
$
   e^\top Xe = \sum_{i,j} X_{ij}/n = 0. 
$
For a permutation matrix $P_\Gamma$, we write
$
X^\Gamma=P_\Gamma XP_\Gamma^\top.
$
Every permutation preserves the constant vector, so
\[
P_\Gamma e=P_\Gamma^\top e=e.
\]
Consequently,
\[
P_\Gamma JP_\Gamma^\top=J,
\qquad
X^\Gamma=A^\Gamma-\alpha_{00} J, \text{ and }
\]
\[
e^\top X^\Gamma e=e^\top Xe=0.
\]
Permutation matrices are orthogonal, so they also preserve the Frobenius norm:
$
\|X^\Gamma\|_F^2=\|X\|_F^2.
$
The Frobenius norm itself is
\begin{align*}
    \|X\|_F^2 &= \sum_{i,j} X_{ij}^2 \\
    &= \sum_{i,j} \lp A_{ij} - \alpha_{00} \rp^2 \\
    &= \sum_{i,j} A_{ij}^2 + n^2 \alpha_{00}^2 - 2 \alpha_{00} \sum_{i,j} A_{ij} \\
    &= \sum_{i,j} A_{ij}^2 + n^2 \alpha_{00}^2 - 2 n^2 \alpha_{00}^2 \\
    &= \sum_{i,j} A_{ij}^2 - n^2 \alpha_{00}^2 \\
    &= n^2E_{\mathrm{nc}}(A) \quad ; E_{\mathrm{nc}}(A) = \frac{1}{n^2} \|A\|_F^2 - \alpha_{00}^2
\end{align*}

\paragraph{Low frequency energy fraction $F_{K,M}(A)$ in terms of $X$.}
Note that the constant coefficient in the centered $X$ is zero, that is, $\alpha_{00}(X) =0$.
Recollect the low frequency set 
\[
\Omega_{K,M}
=
\{(a,b) \in \mathcal{F}_M^\circ:0<a^2+b^2\leq K^2\},
\]
with indices restricted to the chosen transform’s frequency grid $\mathcal F_M$. Because $M\geq K$, this entire set lies in $\mathcal F_M$.
Define $\mathcal Q_K$ as the Frobenius orthogonal projection onto the nonconstant two dimensional frequency set $\Omega_{K,M}$.
For any permutation $\Gamma$, orthogonality gives, 
\[
\begin{aligned}
\|\mathcal Q_K(X^\Gamma)\|_F^2
&=
n^2\sum_{(a,b)\in\Omega_{K,M}}
|\alpha_{ab}(A^\Gamma)|^2.
\end{aligned}
\]
Dividing by $\|X\|_F^2=n^2E_{\mathrm{nc}}(A)$ gives
\[
F_{K,M}(A^\Gamma)
=
\frac{\|\mathcal Q_K(X^\Gamma)\|_F^2}{\|X\|_F^2}.
\]

\paragraph{Deriving bound for $\|\mathcal Q_K(X^\Gamma)\|_F^2$.}
Let the real orthonormal cosine basis for DCT be $u_0, u_1, \ldots, u_{n-1}$, and here $u_0=e$. Let $H_K$ project onto the nonconstant one dimensional frequencies at most $K$. That is, 
\[
H_K=\sum_{a=1}^{ K}u_au_a^\top,
\]
assuming these frequencies are supported. Its rank is
$
d_K= K.
$
Similarly, for DFT, the cosine and sine basis can be defined using the DCT basis, 
\[
c_a=\frac{u_a+u_{-a}}{\sqrt2},
\qquad
s_a=\frac{u_a-u_{-a}}{\sqrt2\,\mathrm i}.
\]
In the real DFT basis, the orthogonal projector $H_K$ onto the nonconstant frequencies is
\[
H_K
=
\sum_{a=1}^{ K}
(c_ac_a^\top+s_as_a^\top),
\]
so the rank is
$
d_K=2 K.
$
This formula assumes the selected frequencies exclude the Nyquist mode, as ensured by the restriction $2M+1\leq n$.
For either transform, $H_K$ is a real orthogonal projection:
\[
H_K^\top=H_K,
\qquad
H_K^2=H_K,
\qquad
\operatorname{tr}(H_K)=d_K.
\]
Every selected basis vector is orthogonal to $e$, giving
$
H_Ke=0,
\,\,
H_KP_0=P_0H_K=0.
$

Every retained low frequency tensor component has either a nonconstant first coordinate in $H_K$, or a constant first coordinate and a nonconstant second coordinate in $H_K$.
These two classes are orthogonal.
Consequently,
\begin{align}
\|\mathcal Q_K(X^\Gamma)\|_F^2
\leq
\|H_KX^\Gamma\|_F^2
+
\|P_0X^\Gamma H_K\|_F^2. \label{eq:orth_perm_proj}
\end{align}

\paragraph{Deriving $\mathbb E_\Gamma [\|\mathcal Q_K(X^\Gamma)\|_F^2]$.} To derive the expectation, we use \Cref{lem:perm_avg}.
First, let's start with $\mathbb E_{\Gamma}[\|H_KX^\Gamma\|_F^2]$. Since $H_K^\top H_K=H_K$ and cyclicity of trace,
\[
\begin{aligned}
\|H_K X^\Gamma\|_F^2
&=
\operatorname{tr}\bigl((H_K X^\Gamma)^\top H_K X^\Gamma\bigr)\\
&=
\operatorname{tr}\bigl((X^\Gamma)^\top H_K X^\Gamma\bigr)\\
&=
\operatorname{tr}\bigl(H_K X^\Gamma(X^\Gamma)^\top\bigr).
\end{aligned}
\]
Also,
$
X^\Gamma(X^\Gamma)^\top =(P_\Gamma XP_\Gamma^\top)(P_\Gamma X^\top P_\Gamma^\top) 
=P_\Gamma XX^\top P_\Gamma^\top,
$
because $P_\Gamma^\top P_\Gamma=I$. Hence
\[
\mathbb E_\Gamma\|H_K X^\Gamma\|_F^2
=
\operatorname{tr}
\left(
H_K \,\mathbb E_\Gamma[P_\Gamma XX^\top P_\Gamma^\top]
\right).
\]
Apply the averaging identity in \Cref{lem:perm_avg} with $Z=XX^\top$. Its two relevant scalars are
\[
\operatorname{tr}(XX^\top)=\|X\|_F^2,
\text{ and }
e^\top XX^\top e
=
(X^\top e)^\top(X^\top e)
=
\|X^\top e\|_2^2.
\]
Therefore,
\[
\begin{aligned}
\mathbb E_\Gamma\|H_K X^\Gamma\|_F^2
={}
\|X^\top e\|_2^2\operatorname{tr}(H_K P_0)
+
\frac{\|X\|_F^2-\|X^\top e\|_2^2}{n-1}
\operatorname{tr}\bigl(H_K(I-P_0)\bigr).
\end{aligned}
\]
Since $H_K P_0=0$,
$
\operatorname{tr}(HP_0)=0,
$
and
$
\operatorname{tr}\bigl(H(I-P_0)\bigr)
=
\operatorname{tr}(H)
=
d_K.
$
This results in
\begin{align}
\mathbb E_\Gamma\|H_KX^\Gamma\|_F^2
=
\frac{d_K}{n-1}
\left(\|X\|_F^2-\|X^\top e\|_2^2\right). \label{eq:orth_perm_proj_1}
\end{align}

Next, focusing on $\mathbb E_\Gamma[\| P_0 X^\Gamma H_K \|_F^2]$, we get
\[
\begin{aligned}
P_0X^\Gamma H_K
&=ee^\top P_\Gamma XP_\Gamma^\top H_K\\
&=ee^\top XP_\Gamma^\top H_K\\
&=ev^\top P_\Gamma^\top H_K \qquad ;\text{define } v = X^\top e \\
&=e(H_KP_\Gamma v)^\top. \\
\| P_0X^\Gamma H_K \|_F^2& = \|e\|_2^2 \|H_KP_\Gamma v\|_2^2  \\
&= \|H_KP_\Gamma v\|_2^2 \\
&=v^\top P_\Gamma^\top H_K P_\Gamma v\\
&=\operatorname{tr}(H_K P_\Gamma vv^\top P_\Gamma^\top). \\
\mathbb E_\Gamma\|H_K P_\Gamma v\|_2^2
&=
\operatorname{tr}
\left(
H_K\,\mathbb E_\Gamma[P_\Gamma vv^\top P_\Gamma^\top]
\right).
\end{aligned}
\]

Apply the averaging identity from \Cref{lem:perm_avg} again, now with $Z=vv^\top$. We have
$
\operatorname{tr}(vv^\top)=\|v\|_2^2,
$
and, because $e^\top v=0$,
$
e^\top vv^\top e=(e^\top v)^2=0.
$
Thus
\[
\mathbb E_\Gamma[P_\Gamma vv^\top P_\Gamma^\top]
=
\frac{\|v\|_2^2}{n-1}(I-P_0).
\]
Substitution gives
\begin{align}
\mathbb E_\Gamma\|H_K P_\Gamma v\|_2^2
&=
\frac{\|v\|_2^2}{n-1}
\operatorname{tr}\bigl(H_K(I-P_0)\bigr) \nonumber \\
&=
\frac{d_K}{n-1}\|v\|_2^2 = \frac{d_K}{n-1} \|X^\top e\|_2^2. \label{eq:orth_perm_proj_2}
\end{align}
Adding the two bounds \Cref{eq:orth_perm_proj_1,eq:orth_perm_proj_2} and dividing by $\|X\|_F^2$ proves the result.
\end{proof}

\section{
Proof of Theorem~\ref{thm:roughness_controls_low_frequency}}
\label{app:proof_roughness_low_freq}
\begin{proof}
Since $K\leq M$, every frequency in $\Omega_{K,M}$ belongs to $\mathcal F_M^\circ$.
The full nonconstant energy therefore decomposes as
$$
\begin{aligned}
E_{\mathrm{nc}}(A)
&=
\sum_{(a,b)\in\Omega_{K,M}}E_{ab}(A) + 
\sum_{(a,b)\in\mathcal F_M^\circ\setminus\Omega_{K,M}}
E_{ab}(A) + 
\sum_{(a,b)\in\mathcal I_n^2\setminus\mathcal F_M}
E_{ab}(A).
\end{aligned}
$$
Here $E_{\mathrm{nc}}(A^\pi)=E_{\mathrm{nc}}(A)$ by permutation invariance.
Consequently,
\begin{align*}
1-F_{K,M}(A^\pi)
&=
\frac{
\sum_{(a,b)\in\mathcal F_M^\circ\setminus\Omega_{K,M}}
E_{ab}(A^\pi)
}{
E_{\mathrm{nc}}(A)
}
+
\frac{\sum_{(a,b)\in\mathcal I_n^2\setminus\mathcal F_M}
E_{ab}(A)}{E_{\mathrm{nc}}(A)} \\
&= \frac{
\sum_{(a,b)\in\mathcal F_M^\circ\setminus\Omega_{K,M}}
E_{ab}(A^\pi)
}{
E_{\mathrm{nc}}(A)
}
+ \tau(A^\pi).
\end{align*}
Every frequency in the first sum satisfies $r(a,b)^2>K^2$.
Thus,
$$
\begin{aligned}
K^2\bigl(1-F_{K,M}(A^\pi)-\tau(A^\pi)\bigr)
&\leq
\frac{
\sum_{(a,b)\in\mathcal F_M^\circ\setminus\Omega_{K,M}}
r(a,b)^2E_{ab}(A^\pi)
}{
E_{\mathrm{nc}}(A)
}\\
&\leq R(A^\pi).
\end{aligned}
$$
Rearranging proves the first assertion.
Applying the bounds defining $\mathcal A_n(\rho,\varepsilon)$ proves the uniform lower bound.

If $\mathcal A_n(\rho,\varepsilon)$ is nonempty, there exists a feasible permutation with roughness at most $\rho$.
Every roughness minimizer over the same tail constrained feasible set therefore also has roughness at most $\rho$.
It consequently belongs to $\mathcal A_n(\rho,\varepsilon)$.
\end{proof}

\section{Spectral Graphon Estimation Algorithm}
\label{app:algorithm}


\Cref{alg:spectral_graphon,alg:greedy_refine} summarize our estimator that approximately minimize the objective in \Cref{eq:ordering_objective}.
Given graphs
$
A_i\in\{0,1\}^{n_i\times n_i}
$
with potentially different numbers of nodes and no vertex correspondence, our goal is to find a permutation
$
\pi_i\in \mathfrak S_{n_i}
$
for each graph such that the reordered graphs admit smooth and mutually aligned spectral representations.
Once the orderings are determined, the graphs are mapped into a common spectral coefficient space, their coefficients are aggregated, and the resulting coefficients are used to reconstruct the graphon.

\paragraph{Spectral representation.}
Let
$
A_i^{\pi}
=
P_{\pi}A_iP_{\pi}^{\top}
$
denote graph $i$ under permutation $\pi$.
We consider two spectral transforms,
$
\mathcal{T}\in\{\mathrm{DFT},\mathrm{DCT}\},
$
and retain frequencies up to a common bandwidth $M$.
Although the graphs may have different sizes, using the same $M$ maps every graph into a coefficient representation of dimension $\mathcal{O}(M^2)$.

For the DFT representation, $\mathcal{T}_M$ denotes projection onto the symmetric real Fourier basis with frequencies up to $M$.
The DFT is implemented using the fast Fourier transform and contains cosine, sine, and mixed interaction terms.
It provides a periodic representation and is therefore particularly natural when the latent graphon geometry is periodic.

For the DCT representation, $\mathcal{T}_M$ denotes projection onto the orthonormal cosine basis
$
\phi_0(x)=1,
\,
\phi_m(x)=\sqrt{2}\cos(\pi m x),
\, m\geq 1.
$
The DCT does not impose periodic agreement between the two endpoints of the latent interval and is therefore better suited to nonperiodic graphons.

For either transform, let
$
z_i(\pi)
$
denote the vector of retained nonconstant coefficients after weighting each coefficient by the norm of its associated basis function.
Consequently, the squared entries of $z_i(\pi)$ correspond to the energy contributed by the respective spectral components.
For a component indexed by frequencies $(a,b)$, we associate the radial frequency
$
r(a,b)
=
\sqrt{a^2+b^2}.
$
Marginal components have radius $r(a,0)=a$.
We measure spectral roughness and coherence as defined in \Cref{sec:graphon_estimation_short}.

For graphs of different sizes, we use
$$
w_i
=
\frac{
\sqrt{n_i(n_i-1)/2}
}{
\sum_{j=1}^N
\sqrt{n_j(n_j-1)/2}
}.
$$
This gives larger graphs greater influence because their spectral coefficients are estimated from more edges, while the square root prevents the largest graph from dominating the objective.

\paragraph{Multiple initializations.}
Direct optimization of \Cref{eq:ordering_objective} over all
$
\prod_i n_i!
$
possible permutations is infeasible and highly nonconvex.
We therefore first construct a small set
$
\mathcal P_i
$
of structurally different candidate orderings for every graph.
Our implementation considers degree ordering, adjacency spectral ordering, Fiedler ordering, and farthest neighbourhood ordering, together with their reversals.
Additional initializations can be included without changing the algorithm.

For each
$
\pi\in\mathcal P_i
$,
we compute
$
z_i(\pi)
$
and its roughness.
We choose the graph with the largest weight as the reference graph and select its minimum roughness candidate.
Its low frequency coefficient vector provides the initial spectral template.
For every remaining graph, the initialization is chosen by balancing its spectral roughness against its cosine similarity with this reference template, as shown in \Cref{alg:spectral_graphon}.
This step allows the method to select among globally different candidate orderings before local refinement begins.

\paragraph{Greedy permutation refinement.}
Starting from the selected initial permutations, we iteratively refine each graph while holding the remaining graph orderings fixed.
At every outer iteration, we form the current weighted spectral template
$
\tau
=
\sum_{i=1}^N
w_i z_{i}(\pi_i).
$

For each graph, \textsc{GreedyRefine} (\Cref{alg:greedy_refine}) constructs candidate permutations from three types of moves: swapping two nodes, reversing a contiguous segment, and removing and reinserting a node at another position.
Segment reversals and insertion moves allow the optimization to make substantially larger changes than adjacent swaps alone.

For every proposed permutation, the corresponding spectral coefficients are recomputed and the joint objective in \eqref{eq:ordering_objective} is evaluated.
The candidate producing the largest decrease is accepted.
Refinement of graph $i$ terminates when no tested candidate improves the objective by more than $\varepsilon$, or after $S$ accepted refinement steps.
After all graphs have been updated, the spectral template is recomputed and another outer iteration begins.
The outer optimization stops when
$
J^{(t-1)}-J^{(t)}
\leq
\varepsilon
$
or after at most $T$ iterations.
Since only objective decreasing moves are accepted, the sequence of objective values is nonincreasing.

\paragraph{Graphon reconstruction.}
After the permutations have converged, we recompute the retained transform coefficients from each reordered graph,
$
\widehat{\alpha}^{\,i}
=
\mathcal T_M
\left(
P_{\pi_i}A_iP_{\pi_i}^{\top}
\right).
$
The common spectral representation allows coefficients obtained from graphs of different sizes to be aggregated directly.
We compute
$
\overline{\alpha}
=
\sum_{i=1}^N
w_i\widehat{\alpha}^{\,i},
$
and reconstruct the graphon using
$$
\widehat W(x,y)
=
\sum_{(a,b)\in\mathcal F_M}
\overline{\alpha}_{ab}\phi_{ab}(x,y),
$$
where $\mathcal F_M$ denotes the retained DFT or DCT basis.
The resulting estimate is clipped to $[0,1]$ when necessary.
We return
$$
\widehat W(x,y)
=
\operatorname{clip}_{[0,1]}
\left(
\frac{
\operatorname{Re}\widehat W(x,y)
+
\operatorname{Re}\widehat W(y,x)
}{2}
\right).
$$
The reconstruction includes the constant coefficient and all retained marginal coefficients.

\paragraph{Parameters.}
The bandwidth $M$ determines the spectral resolution of the estimator.
A larger $M$ captures finer graphon structure but also retains more sampling noise.
The radius $K$ determines which coefficients contribute to the roughness and coherence term. 
The parameters $\lambda_R$ and $\lambda_C$ determine the tradeoff between low spectral roughness and agreement across graphs.
The limits $T$ and $S$ bound the number of outer template updates and greedy permutation updates, respectively.
The tolerance $\varepsilon$ controls early stopping.
The same $M$ and $K$ are used across all graphs so that their spectral representations have identical dimensions.
For DFT, $M$ must additionally satisfy the frequency range supported by the smallest graph.
For DCT, frequencies up to $n_i-1$ are available for graph $i$, although in practice we use $M\ll\min_i n_i$.

\paragraph{Computational complexity.}
Let
$
C_i=|\mathcal P_i|
$
be the number of initialization candidates for graph $i$, and let
$
L_i
$
be the number of candidate permutation moves evaluated during one greedy refinement step.
Computing a full two dimensional FFT or DCT of an
$
n_i\times n_i
$
adjacency matrix requires
$
\mathcal{O}(n_i^2\log n_i)
$
time, while extracting and manipulating the retained $M$ frequency coefficients requires
$
\mathcal{O}(M^2)
$
time.
Since $M\ll n_i$, the transform cost dominates.

Evaluating all initialization candidates therefore requires
$$
\mathcal{O}\left(
\sum_{i=1}^N
C_i n_i^2\log n_i
\right)
$$
time once the candidate permutations have been generated.
Generation of the initial permutations itself costs
$
\mathcal{O}(n_i^2)
$
for degree ordering.
With dense eigendecomposition, adjacency spectral and Fiedler initializations require
$
\mathcal{O}(n_i^3)
$
time per graph.
Exact computation of all pairwise neighbourhood profile distances also requires
$
\mathcal{O}(n_i^3)
$
time for a dense graph.
These initialization costs are incurred only once.

During greedy refinement, evaluating $L_i$ candidates for graph $i$ costs
$
\mathcal{O}\left(
L_i n_i^2\log n_i
\right).
$
Hence the worst case refinement cost over $T$ outer iterations and at most $S$ greedy steps is
$$
\mathcal{O}\left(
TS
\sum_{i=1}^N
L_i n_i^2\log n_i
\right).
$$
In our implementation, $\mathcal N(\pi)$ is a bounded set of selected moves, so $L_i$ is treated as a user controlled constant or small budget.
If every possible swap, segment reversal, and insertion were evaluated exhaustively, then
$
L_i=\Theta(n_i^2)
$
and the refinement cost would increase to
$
\mathcal{O}\left(
TS
\sum_{i=1}^N
n_i^4\log n_i
\right),
$
which is not used in practice.

Once the permutations have been determined, the final transforms require
$
\mathcal{O}\left(
\sum_{i=1}^N
n_i^2\log n_i
\right)
$
time and coefficient averaging requires only
$
\mathcal{O}(NM^2)
$.
If the estimate is evaluated directly from the retained basis on a
$
G\times G
$
output grid, reconstruction costs
$
\mathcal{O}(G^2M^2)
$.
Thus, for fixed candidate budgets, fixed $M$, and a small number of optimization iterations, the dominant cost is the spectral transformation of the observed adjacency matrices.

%% file: sections/appendix_exp.tex
\section{Experimental Details and Additional Results}
\label{app:exp}

In this section, we provide the full experimental details and more results. We obtain all the results for graph classification using 1 NVIDIA GeForce RTX 4090 with 24 GB of memory and graphon estimators using Apple M2 Pro with 32 GB of memory. A functioning code repository is provided as a zip file
in the supplementary material.

\subsection{Synthetic graphons and sampling protocol}

\Cref{tab:graphons} defines the 17 graphons used in the estimation experiments.
IDs 1 through 9 are monotone examples.
IDs 0 and 10 through 16 include non-monotonic distance-based structure and stochastic block models. 
This collection tests whether an estimator can recover both smooth variation and localized community structure.

For each graphon, graphs are sampled according to the model in \Cref{sec:prelims}.
Latent positions are sampled independently and uniformly from $[0,1]$.
Conditional on these positions, the entries above the diagonal are sampled independently as Bernoulli random variables with probabilities determined by the graphon.
The adjacency matrix is symmetric and has a zero diagonal.
The latent positions are unavailable to the estimation methods.

\begin{table}[h!]
  \centering
  \small
  \caption{\textbf{Graphons used in the experiments.} $n$-SBM$(p,q)$ refers to $n$ blocks of the Stochastic Block Model with in-class connection probability $p$ and out-of-class probability $q$.}
  \label{tab:graphons}
    \renewcommand{\arraystretch}{1.5}
  \begin{tabular}{ccl}
    \toprule
    & \textbf{ID} & \textbf{Graphon $W(x,y)$} \\
    \midrule

    \multirow{9}{*}{\begin{sideways}Monotone\end{sideways}}
      & 1 & $xy$ \\
      & 2 & $\exp[-(x^{0.7}+y^{0.7})]$ \\
      & 3 & $\frac{1}{4}(x^2+y^2+\sqrt{x}+\sqrt{y})$ \\
      & 4 & $\frac{1}{2}(x+y)$ \\
      & 5 & $\{1+\exp[-2(x^2+y^2)]\}^{-1}$ \\
      & 6 & $\{1+\exp[-(\max(x,y)^2+\min(x,y)^2)]\}^{-1}$ \\
      & 7 & $\exp[-\max(x,y)^{0.75}]$ \\
      & 8 & $\exp[-\frac{1}{2}(\min(x,y)+\sqrt{x}+\sqrt{y})]$ \\
      & 9 & $\log[1+\max(x,y)]$ \\
    \midrule

    \multirow{8}{*}{\begin{sideways}Non-Monotone\end{sideways}}
      & 0 &
      $0.9\bigl\{
      \exp[-\frac{1}{\alpha^2}(y^2+(x-1)^2)]
      +\exp[-\frac{1}{\alpha^2}((y-1)^2+x^2)]
      +\exp[-\frac{1}{\alpha^2}(\sin(3\pi/4)x+\cos(3\pi/4)y)^2]
      \bigr\}$ \\

      & 10 & $|x-y|$ \\

      & 11 & $1-|x-y|$ \\

      & 12 & 2-SBM$(p=0.8,q=0)$ with one active community \\

      & 13 & 2-SBM$(p=0,q=0.8)$ \\

      & 14 &
      3-SBM$([0.8,0.1,0.2;\;0.1,0.7,0.15;\;0.2,0.15,0.9])$ \\

      & 15 &
      $\begin{cases}
        4xy, & x,y<0.5,\\
        0.5, & x+y>1.3,\\
        0, & \text{otherwise},
      \end{cases}$ \\

      & 16 &
      $\dfrac{1}{2}$ 2-SBM$(p=0.8,q=0)$
      $+\dfrac{1}{2}$ 8-SBM$(p=0.8,q=0)$ \\
    \bottomrule
  \end{tabular}
\end{table}

\subsection{Spectral diagnostics}
\begin{figure}[h!]
    \centering
    \includegraphics[width=0.8\linewidth]{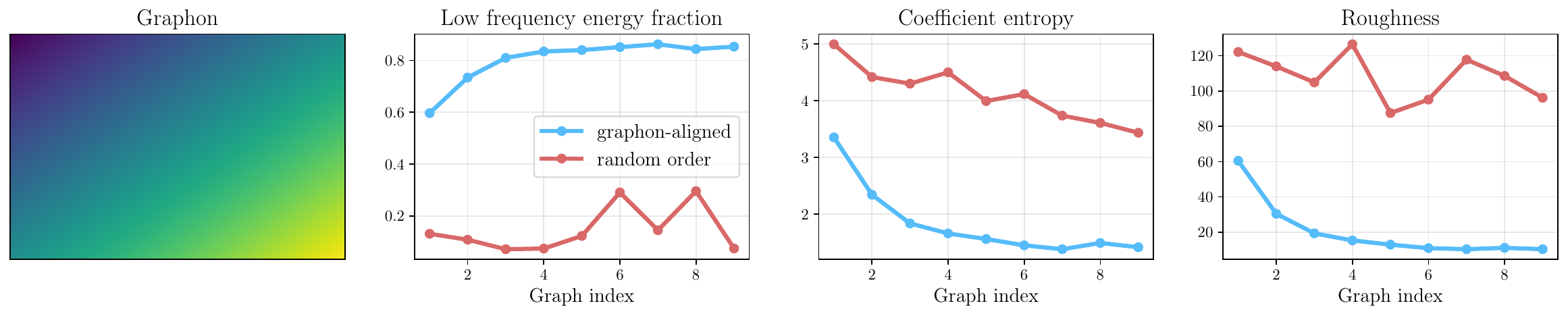}
    \includegraphics[width=0.8\linewidth]{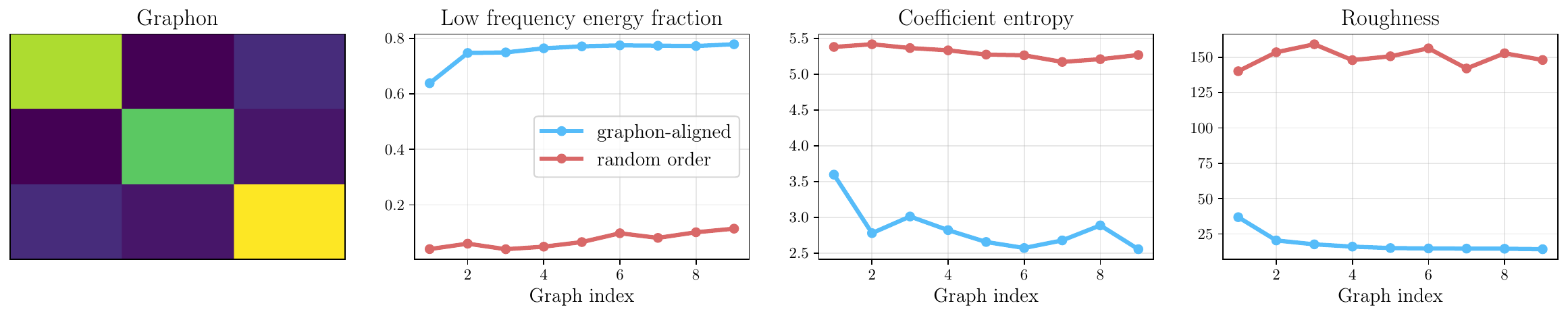}
    \vspace{-0.2cm}
    \caption{Graphon-aligned orderings concentrate more energy at low frequencies.} 
    \label{fig:stats}
    \vspace{-0.2cm}
\end{figure}

The comparisons in \Cref{fig:motivation,fig:stats} show that the displayed graphon aligned orderings concentrate more energy at low frequencies and have lower reported roughness than random orderings. These diagnostics motivate the spectral objective. They do not establish that the optimization procedure recovers those orderings. The distinction is important because the theoretical separation from random permutations is conditional on spectral concentration.

\FloatBarrier

\subsection{Graphon estimation}
\begin{figure}[t]
  \centering

  \begin{subfigure}{\linewidth}
    \centering
    \includegraphics[width=\linewidth]{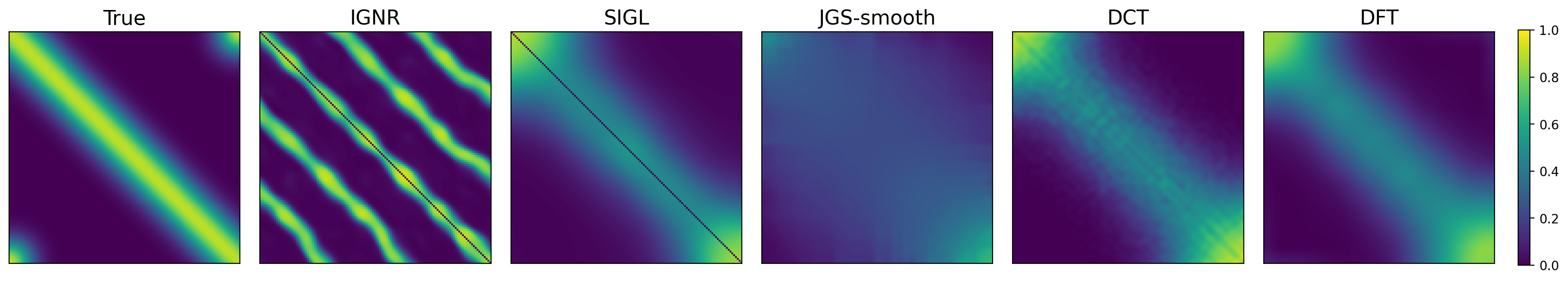}
    \caption{Graphon ID 0}
  \end{subfigure}

  \begin{subfigure}{\linewidth}
    \centering
    \includegraphics[width=\linewidth]{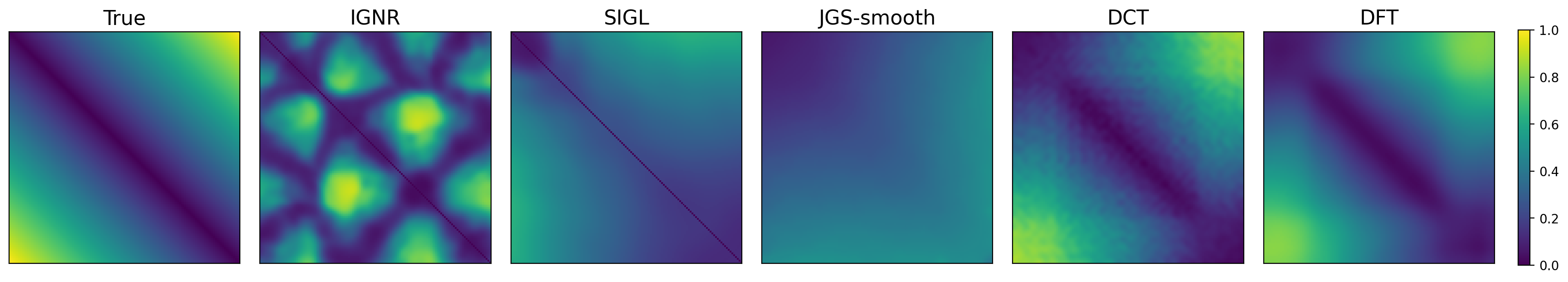}
    \caption{Graphon ID 10}
  \end{subfigure}

  \begin{subfigure}{\linewidth}
    \centering
    \includegraphics[width=\linewidth]{figures/exp/g11_t0.png}
    \caption{Graphon ID 11}
  \end{subfigure}

  \begin{subfigure}{\linewidth}
    \centering
    \includegraphics[width=\linewidth]{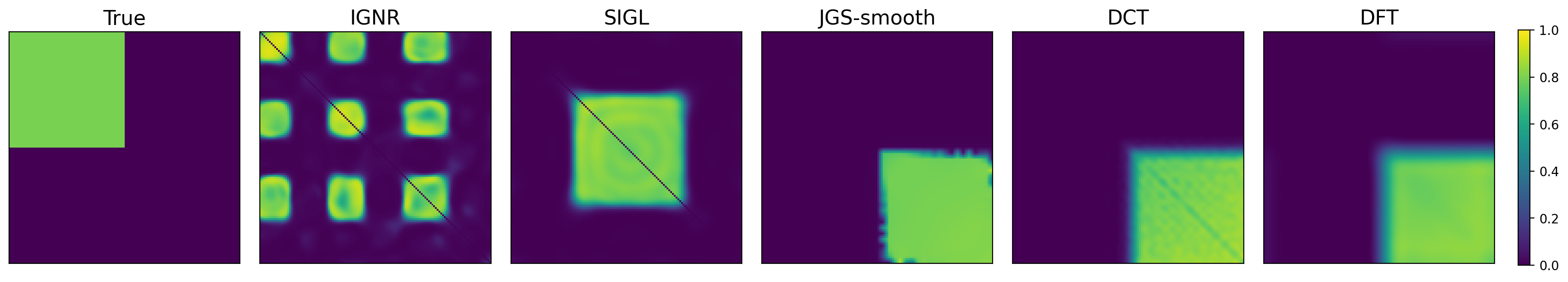}
    \caption{Graphon ID 12}
  \end{subfigure}

  \begin{subfigure}{\linewidth}
    \centering
    \includegraphics[width=\linewidth]{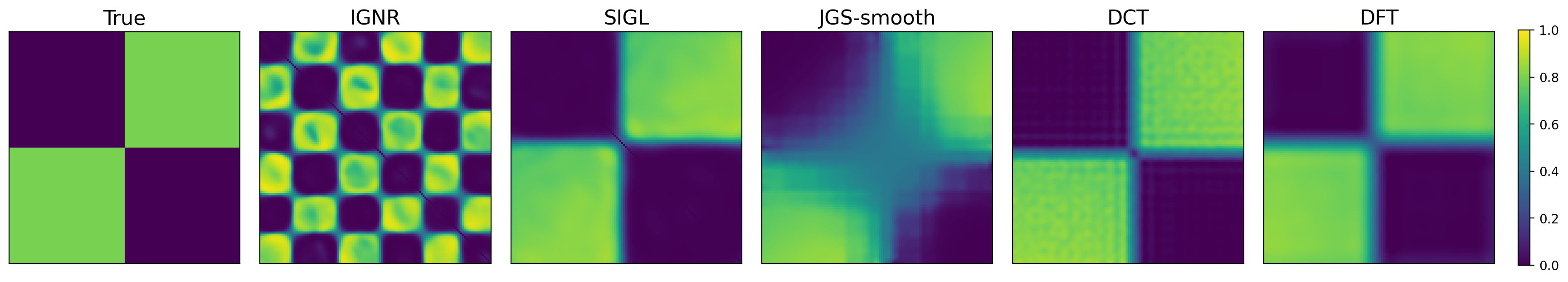}
    \caption{Graphon ID 13}
  \end{subfigure}

  \begin{subfigure}{\linewidth}
    \centering
    \includegraphics[width=\linewidth]{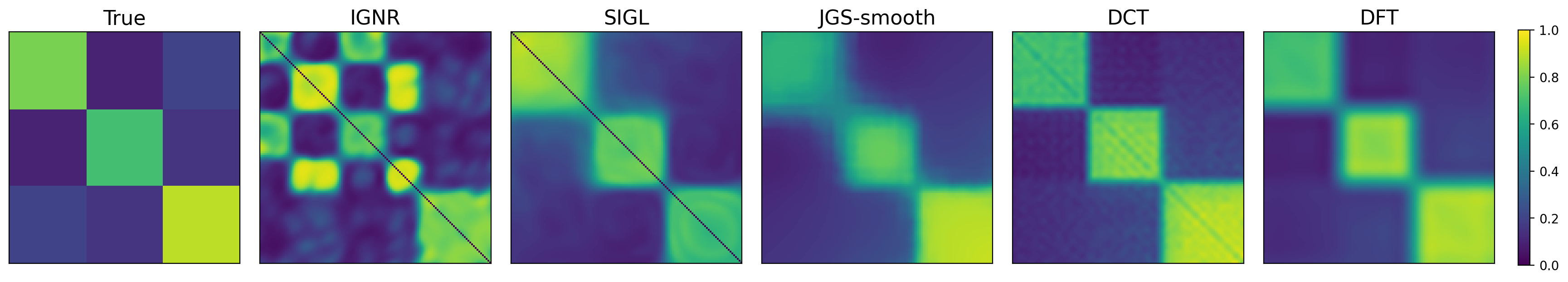}
    \caption{Graphon ID 14}
  \end{subfigure}

  \caption{True and estimated non-monotone graphons for different graphon estimation methods.}
  \label{fig:graphons_estimate_nonmono}
\end{figure}

For each graphon, we generate graphs with $n\in\{100,200,\ldots,900\}$ nodes. Each configuration is repeated over 10 independent trials using random seeds $0,\ldots,9$. All estimated and ground-truth graphons are evaluated on a $128\times128$ uniform grid.
For both proposed estimators, we use $M=40$ frequency components. The DFT-based estimator uses a low-frequency cutoff of $K=5$ and $T=10$ outer iterations. The roughness and coherence regularization coefficients are set to $\lambda_R=1$ and $\lambda_C=200$, respectively. Observations are weighted according to their edge counts during optimization. For DFT, low pass filtering (spectral smoothing) is performed to smooth the estimate using passband and stopband cutoffs of $k_{\mathrm{pass}}=5$ and $k_{\mathrm{stop}}=25$, respectively. These settings are fixed across all graphons, graph sizes, and trials. IGNR, SIGL, and JGS use the default settings from their respective implementations.
\Cref{fig:graphons_estimate_mono,fig:graphons_estimate_nonmono} present selected heatmap comparisons of the true and estimated graphons for representative monotone and non-monotone examples defined in \Cref{tab:graphons}

\begin{figure}[h!]
  \centering
  \begin{subfigure}{\linewidth}
    \centering
    \includegraphics[width=\linewidth]{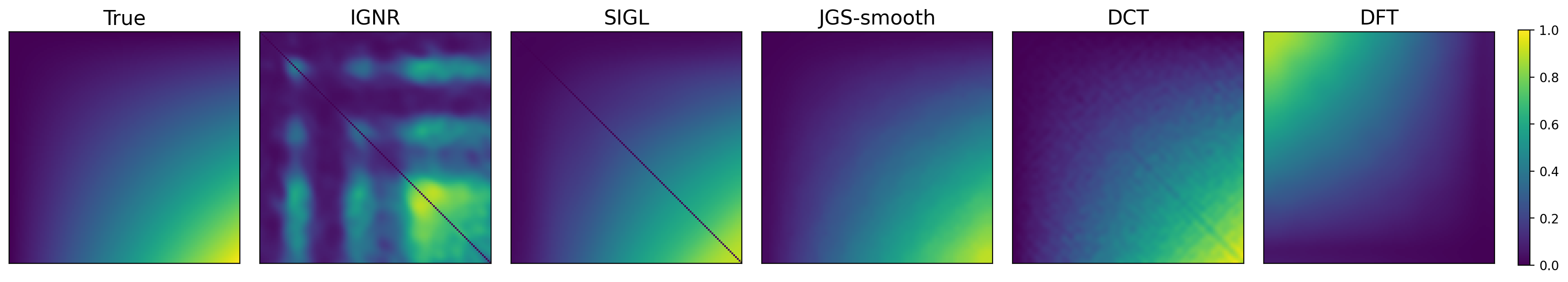}
    \caption{Graphon ID 1}
  \end{subfigure}

  \begin{subfigure}{\linewidth}
    \centering
    \includegraphics[width=\linewidth]{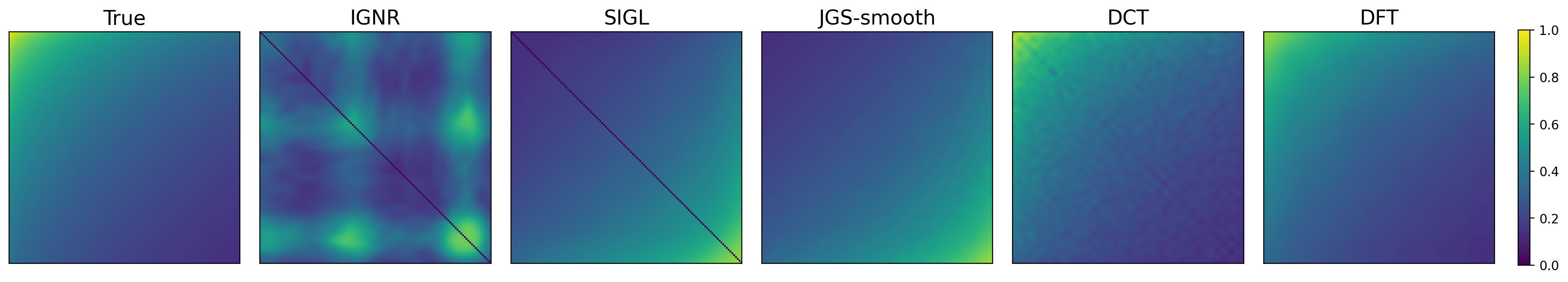}
    \caption{Graphon ID 2}
  \end{subfigure}

  \begin{subfigure}{\linewidth}
    \centering
    \includegraphics[width=\linewidth]{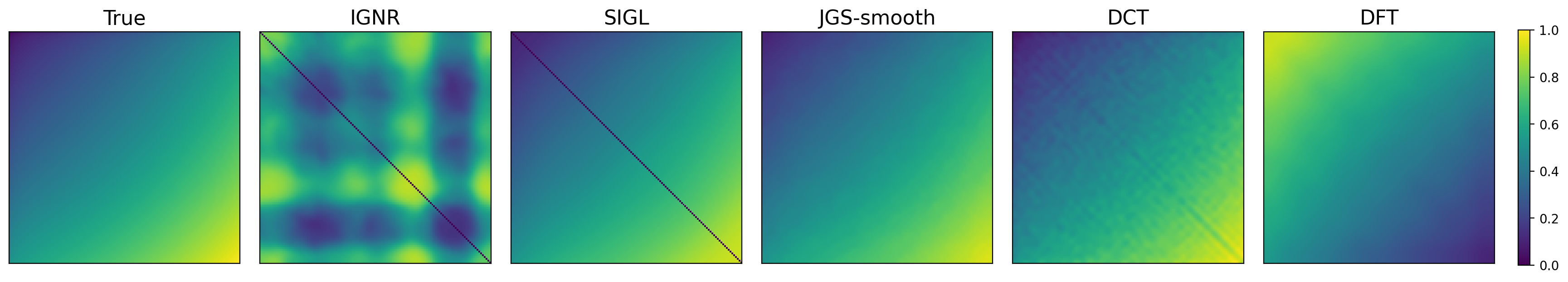}
    \caption{Graphon ID 3}
  \end{subfigure}

  \caption{True and estimated monotone graphons for different graphon estimation methods.}
\vspace{-0.4cm}
  \label{fig:graphons_estimate_mono}
\end{figure}

\begin{figure}[t]\ContinuedFloat
  \centering

  \begin{subfigure}{\linewidth}
    \centering
    \includegraphics[width=\linewidth]{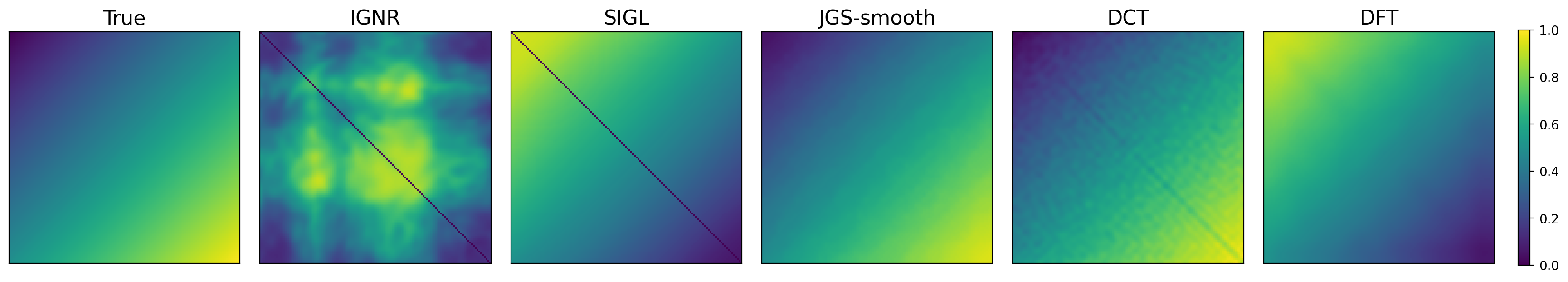}
    \caption{Graphon ID 4}
  \end{subfigure}

  \begin{subfigure}{\linewidth}
    \centering
    \includegraphics[width=\linewidth]{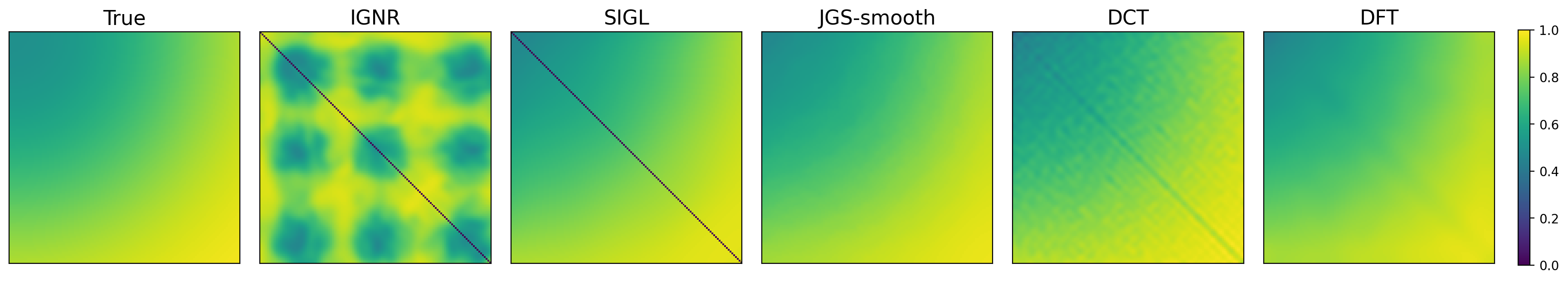}
    \caption{Graphon ID 5}
  \end{subfigure}

  \begin{subfigure}{\linewidth}
    \centering
    \includegraphics[width=\linewidth]{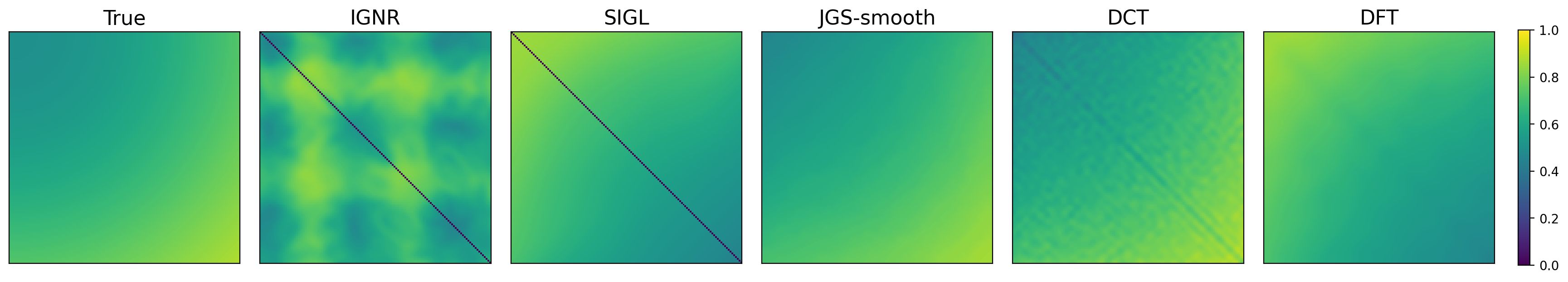}
    \caption{Graphon ID 6}
  \end{subfigure}

  \begin{subfigure}{\linewidth}
    \centering
    \includegraphics[width=\linewidth]{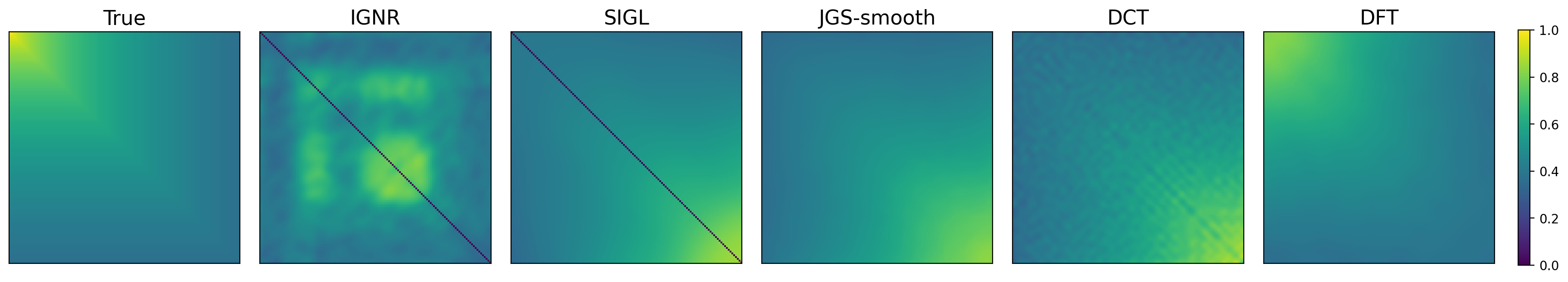}
    \caption{Graphon ID 7}
  \end{subfigure}

  \begin{subfigure}{\linewidth}
    \centering
    \includegraphics[width=\linewidth]{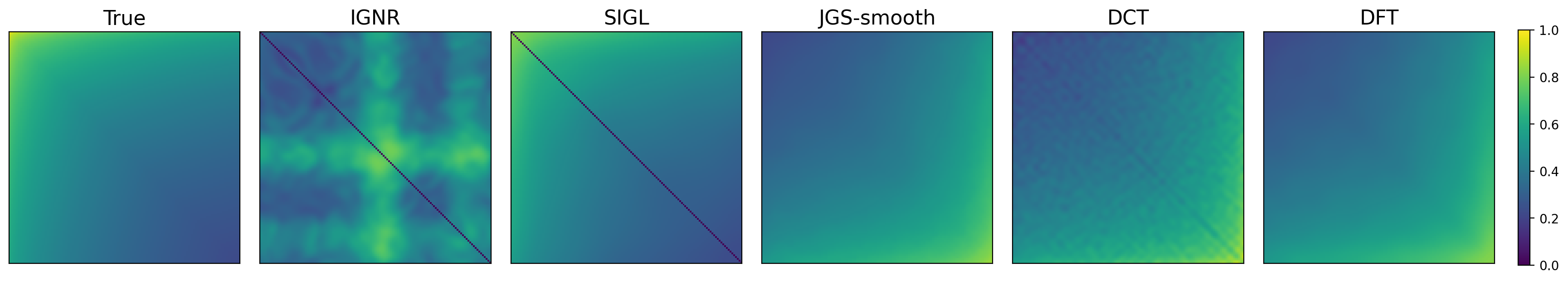}
    \caption{Graphon ID 8}
  \end{subfigure}

  \begin{subfigure}{\linewidth}
    \centering
    \includegraphics[width=\linewidth]{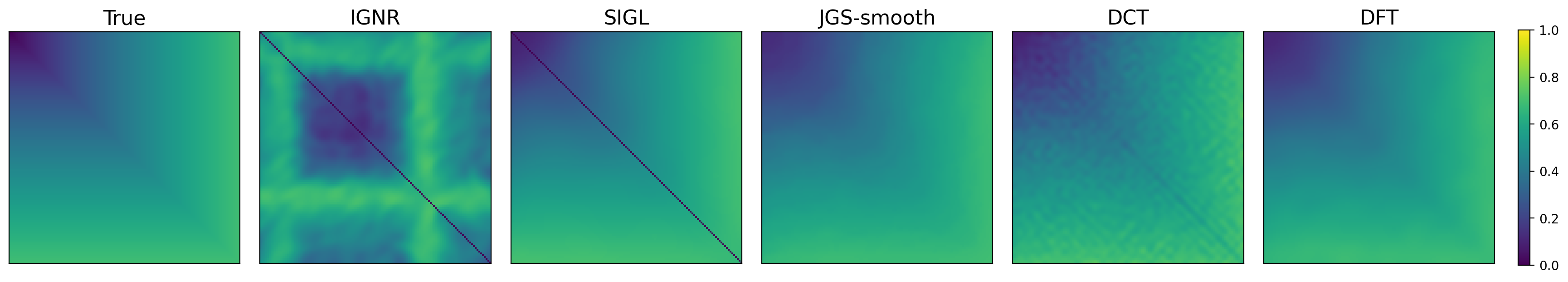}
    \caption{Graphon ID 9}
  \end{subfigure}

  \caption[]{\Cref{fig:graphons_estimate_mono} continued.}
\end{figure}

\FloatBarrier

\paragraph{Symmetry-aware mean squared error.}
We evaluate graphon recovery using a symmetry-aware mean squared error in \Cref{tab:ce_mse_sym}. For true and estimated graphons $W,\widehat W\in\mathbb{R}^{M\times M}$, this metric is defined as
\begin{equation}
\label{eq:mse_sym}
\operatorname{MSE}_{\mathrm{sym}}(W,\widehat W)=
\min\left\{
\frac{1}{M^2}\left\|W-\widehat W\right\|_F^2,\,
\frac{1}{M^2}\left\|PWP^\top-\widehat W\right\|_F^2
\right\},
\end{equation}
where $M=128$ in our experiments and $P$ is the permutation matrix that reverses the grid ordering. Thus, $PWP^\top$ corresponds to reversing both axes of $W$, or equivalently applying the discrete transformation $(x,y)\mapsto(1-x,1-y)$. The minimum accounts for the ambiguity between the original and reversed latent orderings. Lower values indicate better graphon recovery.

\Cref{tab:ce_mse_sym} shows the following: On IDs 1 through 9, JGS and its smoothed variant provide strong reference results.
DFT with smoothing achieves similarly small reported errors on these examples.
At the displayed precision, JGS, JGS-smooth and DFT have identical mean errors, so these entries do not establish a strict ranking.
DCT also produces small errors, although its reported means are generally higher than those of JGS-smooth.
These results indicate that our estimators remain competitive on examples for which degree based ordering is effective.

The clearest improvements occur for the nonmonotonic case on the distance based graphons in IDs 10 and 11.
For ID 10, DFT and DCT obtain mean errors of $0.0017$ and $0.0018$, respectively, compared with $0.0270$ for the strongest evaluated baseline, SIGL.
For ID 11, the corresponding errors are $0.0003$ and $0.0004$, compared with $0.0451$ for JGS.
\Cref{fig:graphon_11} illustrates this distinction for ID 11, where the spectral estimates preserve the diagonal pattern more clearly than the displayed baselines.
Across the nonmonotone examples, DFT has the smallest reported mean error on IDs 0, 10, and 11, while DCT has the smallest mean on IDs 12 and 14. 
The advantages are not uniform.
While SIGL performs best on ID 13, the difference to DCT and DFT are marginal. 
These results support the usefulness of spectral ordering on several nonmonotone structures while also showing some sensitivity to the graphon and transform.

\paragraph{Pearson Correlation.} We also measure absolute Pearson correlation between the estimated and reference graphons, complementing MSE with a measure of association between their spatial patterns.
On the monotone graphons, JGS with smoothing achieves the highest mean correlation on six of the nine examples, while DFT performs best on IDs 2 and 7 and close to JGS in most cases. 

The clearest advantage for our methods is again on the non-monotonic graphons. DFT and DCT achieve the best Pearson correlation for 5 out of 6 cases, with a close, statistically insignificant gap to SIGL on graphon ID 13. These results are consistent with the MSE comparisons and indicate that both spectral estimators capture the spatial patterns of these graphons.

Absolute correlation does not measure probability calibration and treats positive and negative associations equally.
It can therefore assign a high score to an estimate with substantial reconstruction error.
Moreover, if correlation is computed without the reversal allowed by MSE, the two metrics can rank estimates differently because they use different orientation conventions.

\begin{table*}[h!]
\centering\small
  \caption{Absolute Pearson correlation ($|\rho|$) for graphon estimation methods across graphons defined in \Cref{tab:graphons}. Values are reported over 10 independent trials. Larger values are better. Best results are shown in bold.}
  \label{tab:ce_abs_pearson}
  \vspace{-0.2cm}
  \begin{tabular}{clcccccc}
  \toprule
  & \textbf{ID} & \textbf{IGNR} & \textbf{SIGL} & \textbf{JGS} & \textbf{JGS-smooth} & \textbf{DCT} & \textbf{DFT} \\
  \midrule
  \multirow{9}{*}{\begin{sideways}Monotone\end{sideways}} & 1 & $0.4063 \pm 0.23$ & $0.8714 \pm 0.14$ & $0.9995 \pm 0.00$ & $\bm{0.9996 \pm 0.00}$ & $0.9700 \pm 0.09$ & $0.8858 \pm 0.15$ \\
  & 2 & $0.3058 \pm 0.28$ & $0.8636 \pm 0.07$ & $0.8459 \pm 0.00$ & $0.8466 \pm 0.00$ & $0.8855 \pm 0.08$ & $\bm{0.9210 \pm 0.08}$ \\
  & 3 & $0.2452 \pm 0.25$ & $0.9603 \pm 0.00$ & $0.9991 \pm 0.00$ & $\bm{0.9995 \pm 0.00}$ & $0.9966 \pm 0.00$ & $0.9957 \pm 0.00$ \\
  & 4 & $0.4061 \pm 0.30$ & $0.9692 \pm 0.00$ & $0.9992 \pm 0.00$ & $\bm{0.9997 \pm 0.00}$ & $0.9979 \pm 0.00$ & $0.9993 \pm 0.00$ \\
  & 5 & $0.2549 \pm 0.17$ & $0.8534 \pm 0.06$ & $0.9975 \pm 0.00$ & $\bm{0.9988 \pm 0.00}$ & $0.9680 \pm 0.06$ & $0.9472 \pm 0.07$ \\
  & 6 & $0.2987 \pm 0.22$ & $0.8057 \pm 0.04$ & $0.9926 \pm 0.00$ & $\bm{0.9963 \pm 0.00}$ & $0.9784 \pm 0.03$ & $0.9542 \pm 0.04$ \\
  & 7 & $0.2068 \pm 0.22$ & $0.6410 \pm 0.21$ & $0.5218 \pm 0.00$ & $0.5282 \pm 0.00$ & $0.6402 \pm 0.24$ & $\bm{0.8463 \pm 0.24}$ \\
  & 8 & $0.2979 \pm 0.27$ & $\bm{0.8957 \pm 0.08}$ & $0.8327 \pm 0.00$ & $0.8366 \pm 0.00$ & $0.8392 \pm 0.05$ & $0.8787 \pm 0.08$ \\
  & 9 & $0.2488 \pm 0.23$ & $0.8664 \pm 0.21$ & $0.9950 \pm 0.00$ & $\bm{0.9958 \pm 0.00}$ & $0.8931 \pm 0.21$ & $0.8497 \pm 0.24$ \\
  \midrule
  \multirow{6}{*}{\begin{sideways}Non-Monotone\end{sideways}} & 0 & $0.5547 \pm 0.20$ & $0.7725 \pm 0.02$ & $0.5044 \pm 0.03$ & $0.5107 \pm 0.02$ & $0.7820 \pm 0.00$ & $\bm{0.7980 \pm 0.00}$ \\
  & 10 & $0.3633 \pm 0.26$ & $0.7191 \pm 0.28$ & $0.4480 \pm 0.00$ & $0.4435 \pm 0.00$ & $0.9845 \pm 0.00$ & $\bm{0.9856 \pm 0.00}$ \\
  & 11 & $0.3510 \pm 0.26$ & $0.3366 \pm 0.02$ & $0.4475 \pm 0.00$ & $0.4427 \pm 0.00$ & $0.9961 \pm 0.00$ & $\bm{0.9978 \pm 0.00}$ \\
  & 12 & $0.1783 \pm 0.29$ & $0.3851 \pm 0.39$ & $0.3362 \pm 0.01$ & $0.3373 \pm 0.01$ & $0.5999 \pm 0.33$ & $\bm{0.6937 \pm 0.38}$ \\
  & 13 & $0.1693 \pm 0.29$ & $\bm{0.9698 \pm 0.02}$ & $0.7755 \pm 0.08$ & $0.7827 \pm 0.08$ & $0.9661 \pm 0.01$ & $0.9611 \pm 0.01$ \\
  & 14 & $0.2938 \pm 0.11$ & $0.7222 \pm 0.32$ & $0.9007 \pm 0.02$ & $0.9004 \pm 0.02$ & $\bm{0.9291 \pm 0.01}$ & $0.9139 \pm 0.01$ \\
  \bottomrule
  \end{tabular}
  \vspace{-0.4cm}
\end{table*}

\FloatBarrier


\subsection{Interpreting different evaluation metrics}
\label{app:metrics_mismatch}

\Cref{tab:ce_metrics_app} illustrates that different scalar metrics can lead to substantially different conclusions about reconstruction quality. We include Gromov-Wasserstein (GW) error as it is another metric used in neural network based graphon estimators like IGNR \citep{xu2019gromov}. 
GW ranks IGNR first, with a reported error of $0.0994$, compared with $0.1887$ for DFT, $0.1915$ for DCT, and $0.2235$ for SIGL.
The ranking changes under the other metrics.
IGNR has the lowest absolute correlation, and the highest $\mathrm{MSE}_{\mathrm{sym}}$.
DFT achieves the highest correlation, and the lowest $\mathrm{MSE}_{\mathrm{sym}}$, with DCT and SIGL also performing substantially better than IGNR under these two criteria.
Thus, selecting a method solely by its reported GW error would favor an estimate that performs poorly under both measures of agreement with the reference representation.

\begin{figure}[h!]
  \centering
    \includegraphics[width=\linewidth]{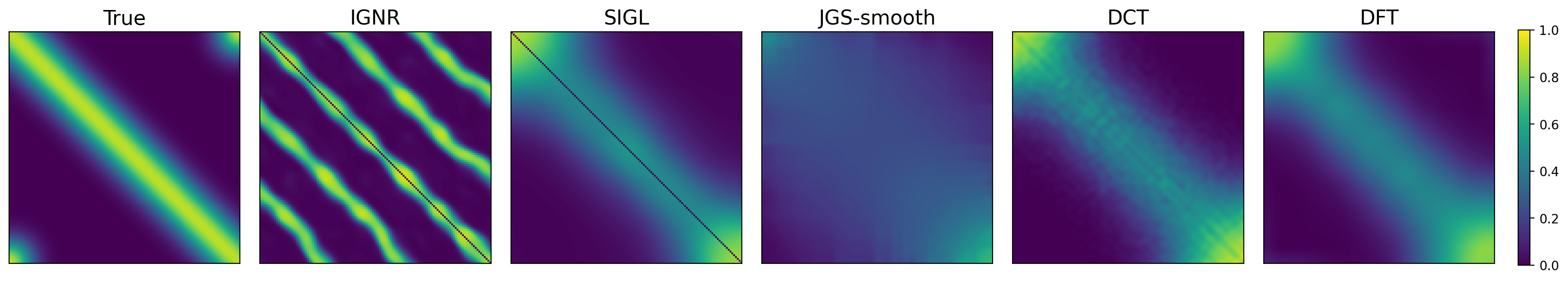}
    \caption{Estimations from different methods on Graphon ID 0 showing the metrics computed may not reliably correspond to the reference graphon.}
  \label{fig:g0_metrics}
\end{figure}

The heatmaps in \Cref{fig:g0_metrics} help explain the practical importance of this disagreement.
The reference contains a dominant diagonal ridge and localized elevated regions near the corners.
The IGNR estimate exhibits several repeated oscillatory bands, producing a visibly different spatial organization in the displayed coordinates.
DCT and DFT produce smoother estimates that more closely resemble the dominant structure, although some detail is blurred or displaced.
SIGL also avoids the repeated oscillations, but its smooth transition does not fully reproduce the narrow reference ridge.
Its relatively high GW score therefore does not correspond to uniformly worse reconstruction under the other reported criteria.

These observations require a distinction between recovering a particular graphon representation and recovering its equivalence class.
Correlation and symmetry aware MSE compare estimates in a restricted set of coordinate systems.
GW instead evaluates agreement through an optimized coupling, whose admissible correspondences need not preserve the displayed coordinate arrangement.
Consequently, a visually different estimate can receive a favorable GW score without reproducing the reference heatmap.
Conversely, visual disagreement alone does not prove that the estimated graphon is structurally incorrect, because a different representation may describe the same random graph model.


This example demonstrates disagreement among evaluation criteria rather than establishing that one criterion is universally reliable.
The reported GW ranking should be interpreted together with its precise objective and numerical solution procedure.
The heatmaps and reference based metrics provide complementary evidence about the recovered representation.
To determine whether the oscillatory IGNR estimate also differs at the level of the underlying random graph model, additional comparisons should examine quantities invariant under graphon equivalence, such as degree distributions and selected subgraph densities.
Agreement on finitely many such quantities would provide supporting evidence, rather than establish equivalence.

\begin{table}[hbtp]
\centering\small
  \caption{Interpretation of different metrics in graphon estimation methods on Graphon 0 from \Cref{tab:graphons}. Absolute Pearson correlation ($|\rho|$), Gromov-Wasserstein (GW) error, and symmetric mean squared error (MSE$_{\mathrm{sym}}$) for a single trial. Best results are shown in \textcolor{applegreen}{\textbf{green}} and worst results in \textcolor{brightmaroon}{\textbf{red}}.}
  \label{tab:ce_metrics_app}
  \begin{tabular}{lcccccc}
  \toprule
  \textbf{Metric} & \textbf{IGNR} & \textbf{SIGL} & \textbf{JGS} & \textbf{JGS-smooth} & \textbf{DCT} & \textbf{DFT} \\
  \midrule
  $|\rho|$ & \textcolor{brightmaroon}{$\bm{0.1415}$} & $0.7772$ & $0.5185$ & $0.5242$ & $0.7823$ & \textcolor{applegreen}{$\bm{0.7977}$} \\
  GW & \textcolor{applegreen}{$\bm{0.0994}$} & $0.2235$ & $0.2576$ & \textcolor{brightmaroon}{$\bm{0.2589}$} & $0.1915$ & $0.1887$ \\
  MSE$_{\mathrm{sym}}$ & \textcolor{brightmaroon}{$\bm{0.1585}$} & $0.0372$ & $0.0720$ & $0.0720$ & $0.0362$ & \textcolor{applegreen}{$\bm{0.0343}$} \\
  \bottomrule
  \end{tabular}
\end{table}

\FloatBarrier

\subsection{Time analysis}

\begin{figure*}[h!]
    \centering
   {\includegraphics[width=0.5\linewidth]{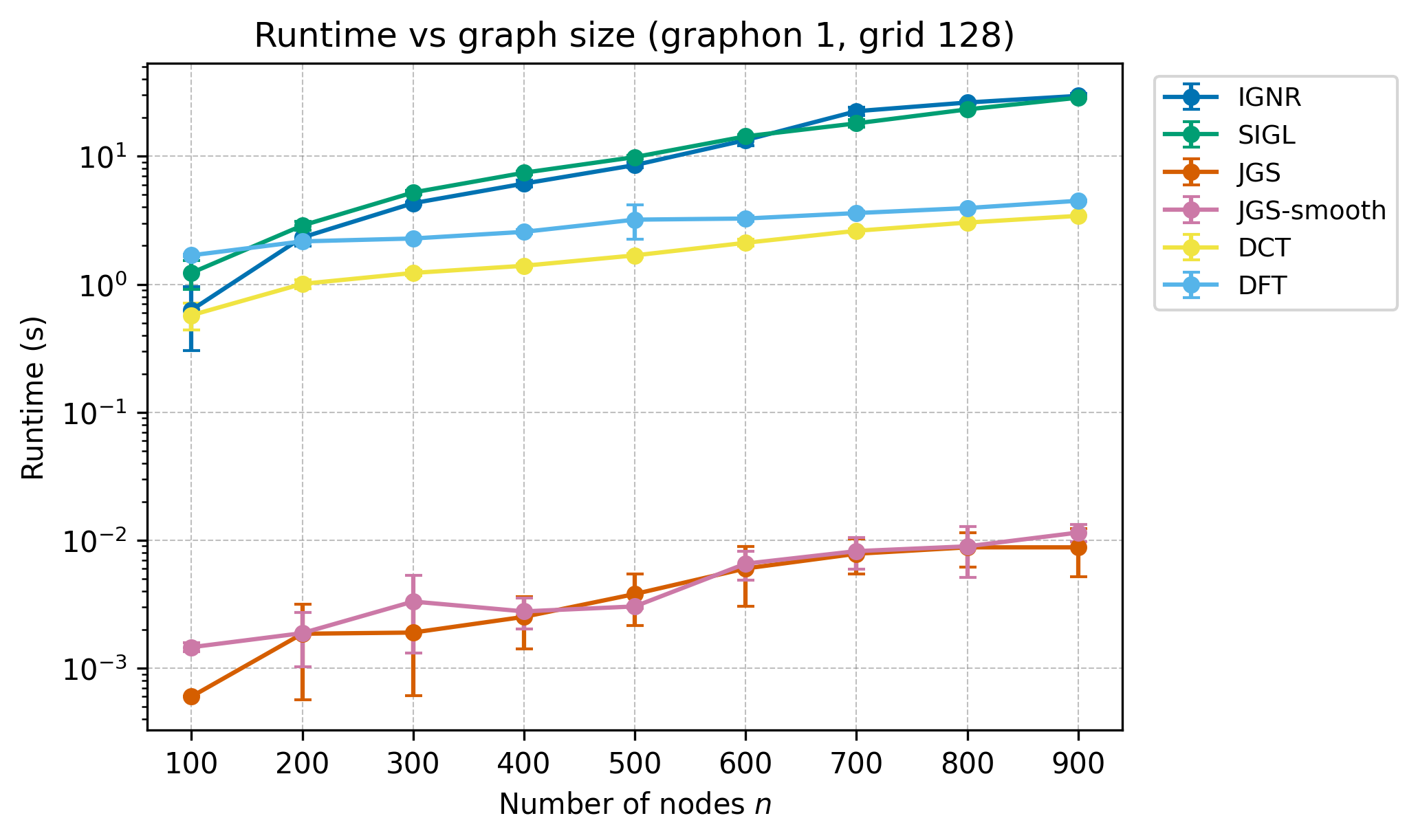}}
    \caption{Runtime versus graph size $n$. Points show mean runtime over five independently sampled graphs with error bars indicate $\pm1$ standard deviation. The reconstruction grid is fixed at $128\times128$.}
    \label{fig:runtime_vs_n}
\end{figure*}

Figure~\ref{fig:runtime_vs_n} presents runtime as a function of graph size $n$ for graphon ID 1. Each point represents the mean over five independently sampled graphs, using a fixed $128\times128$ reconstruction grid. IGNR and SIGL require the longest fitting times and show the strongest dependence on graph size. DCT and DFT exhibit substantially better scaling behaviour, with runtime increasing only modestly as $n$ grows, resulting in clear advantages at larger graph sizes. JGS is consistently the fastest method, with runtimes several orders of magnitude below the remaining approaches. 

\FloatBarrier

\subsection{Graph classification}
We evaluate whether the estimated graphons provide useful structural information for graph classification through data augmentation. There are other such evaluations of graph estimates in learning problems, including graph clustering and testing using graph kernels \citep{sabanayagam2022graphon,sabanayagam2023analysis}.
This experiment complements synthetic reconstruction by assessing the utility of the estimates in a downstream learning task, where reference graphons are unavailable.

We consider IMDB-Binary, IMDB-Multi, COLLAB, and REDDIT-BINARY datasets \citep{morris2020tudataset}.
For each run, the implementation randomly shuffles the dataset and partitions it into approximately $70\%$ training, $10\%$ validation, and $20\%$ test graphs.
A separate graphon is estimated for each class using only its training graphs.
The estimates are reconstructed on a common grid whose resolution is determined by the median number of nodes in the training partition.
Synthetic graphs are added only to the training set.
The reported test accuracy corresponds to the epoch with the highest validation accuracy.
The classifier without augmentation provides a reference for assessing the contribution of the generated graphs.

\paragraph{Augmentation and classifier settings.}
The augmentation procedure mixes pairs of estimated class graphons and generates synthetic graphs with corresponding mixed labels.
The implementation performs ten augmentation rounds.
In each round, it samples a mixing coefficient uniformly from $[0.005,0.01]$ and requests
$\lfloor 0.15N_{\mathrm{train}}/10 \rfloor$
synthetic graphs, where $N_{\mathrm{train}}$ is the original training set size.
Thus, the augmentation budget is approximately $15\%$ of the training set, rather than ten additional graphs per input graph.

\paragraph{GIN training.}
All methods use a Graph Isomorphism Network \citep[GIN;][]{xu2019powerful} with hidden dimension $64$ and batch size $32$.
Training uses Adam with initial learning rate $0.01$ and weight decay $0.0005$.
The learning rate is halved every $100$ epochs.
The configured training budget is $500$ epochs.
The same classifier and augmentation settings are used across graphon estimators.


\paragraph{DFT and DCT.}
For the spectral methods, the frequency budget must satisfy $2M\leq n-1$ for DFT  and $M\leq n-1$ for DCT, where $n$ is the smallest graph size. We therefore consider graphs with at least $20$ nodes, so $M$ can be a reasonable choice. This is not needed for COLLAB as all the graphs contain more than $20$ nodes.
For IMDB-Binary and IMDB-Multi, we set $M=9$ and $K=5$ for DFT and $M=15$ and $K=5$ for DCT; for COLLAB we set $M=15$ and $K=10$ for DFT and $M=20$ and $K=10$ for DCT; and for REDDIT-BINARY we set $M=9$ and $K=5$ for DFT and $M=19$ and $K=5$ for DCT. 
All other spectral estimator hyperparameters remain unchanged.

\Cref{tab:graph_cls,tab:redditb} show that augmentation in general helps to improve the graph classification performance, and augmentations based on DFT and DCT is marginally better than other estimators. Note that IGNR timed out for REDDIT-BINARY evaluation. 
While the reported results provide evidence of downstream utility, particularly on the IMDB datasets, they do not establish statistical significance throughout. 
Therefore, these results only support the effectiveness of our spectral estimators and do not establish superiority over other methods.

\begin{table}[h!]
    \centering
    \caption{Classification accuracy on REDDIT-BINARY.
Values are reported means and standard deviations across 5 runs. Best result in bold.}
    \begin{tabular}{lc}
    \toprule
    \textbf{Method}         & \textbf{REDDIT-BINARY} \\
    \midrule
    vanilla        & $0.9090 \pm 0.01$ \\
    SIGL           & $0.9217 \pm 0.01$ \\
    JGS            & $0.8982 \pm 0.02$ \\
    JGS-smooth     & $0.9181 \pm 0.02$ \\
    \midrule
    DCT (ours)           & $0.9125 \pm 0.01$ \\
DFT (ours) & $\bf{0.9222 \pm 0.01}$ \\
\bottomrule
    \end{tabular}
    \label{tab:redditb}
\end{table}

\subsection{Limitations of current graphon estimation techniques}\label{sec:AppendixLimitations}


Graphons are symmetric measurable functions defined on the unit square with values in $[0,1]$. Consequently, the space of graphons is extremely rich, containing infinitely many possible structures that could be considered in empirical evaluations. Owing to practical constraints, graphon estimation studies typically evaluate methods on a relatively small collection of graphons, and the proposed methods often perform well on these benchmark examples. However, much of the graphon space remains largely unexplored. To illustrate this point, we consider two graphons for which existing methods perform poorly. These examples are adapted from \cite{janson2020graphon} and \cite{han2022g}. Specifically, we define the graphon from \cite{janson2020graphon} by

\[
W(x, y) :=
\begin{cases}
  4xy, & x, y \in \left(0, \tfrac{1}{2}\right), \\[4pt]
  0.5, & x + y > 1.3, \\[4pt]
  0, & \text{otherwise.}
\end{cases}
\]
For the second example, we consider graphon addition, 
\[
W = \lambda W_1 + (1 - \lambda) W_2 \, , 
\]
where $\lambda \in (0,1)$ and $W_1$ and $W_2$ are graphons. In our setting, $W_1$ and $W_2$ are SBM graphons with two and eight communities, respectively: 
$ W_1 =\text{ 2-SBM}(p=0.8,q=0)$ and $W_2 = \text{8-SBM}(p=0.8,q=0)$ with $\lambda = 0.5$.

\begin{figure}[h!]
  \centering

    \centering
    \includegraphics[width=\linewidth]{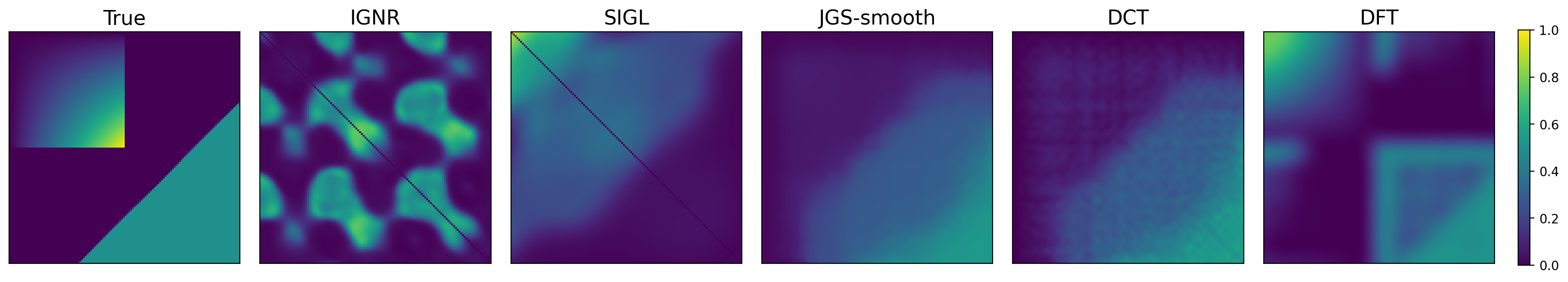}

    \centering
    \includegraphics[width=\linewidth]{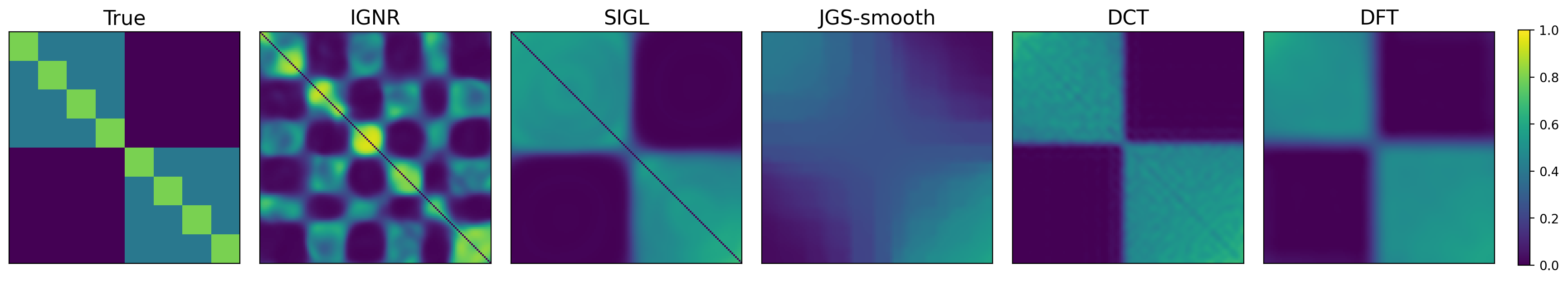}

  \caption{Two graphons that are difficult to estimate using current methods. The graphon in the top row is adapted from \cite{janson2020graphon} and the graphon in the bottom row is modeled as in \cite{han2022g}. }
  \label{fig:TwoUnusualGraphons}
\end{figure}

Figure \ref{fig:TwoUnusualGraphons} shows these graphons together with the corresponding estimates produced by existing methods. Inspection of the estimated graphons reveals that current approaches struggle to accurately recover the structure of both examples.
In particular, they fail to capture the sharp, piecewise-continuous nature of the graphon from \cite{janson2020graphon} and are unable to recover the finer community structure present in the graphon obtained by combining the 2-SBM and 8-SBM graphons. Tables \ref{tab:ce_abs_pearson_unusual} and \ref{tab:ce_mse_sym_unusual} report Pearson correlations and mean squared errors for the different estimation methods on these graphons. These examples also highlight a limitation of current evaluation metrics, as methods can achieve favorable quantitative scores while failing to accurately recover salient structural features of the underlying graphon.

\begin{table*}[!ht]
\centering\small
  \caption{Absolute Pearson correlation ($|\rho|$) for graphon estimation methods for the two graphons in Figure \ref{fig:TwoUnusualGraphons}. Values are reported as mean $\pm$ standard deviation over 10 independent trials. Larger values are better. Best results are shown in bold.}
  \label{tab:ce_abs_pearson_unusual}
  \begin{tabular}{clcccccc}
  \toprule
  & \textbf{Graphon} & \textbf{IGNR} & \textbf{SIGL} & \textbf{JGS} & \textbf{JGS-smooth} & \textbf{DCT} & \textbf{DFT} \\
  \midrule
  & \cite{janson2020graphon} & $0.1439 \pm 0.14$ & $0.3814 \pm 0.08$ & $0.4948 \pm 0.01$ & $\bm{0.5000 \pm 0.01}$ & $0.4968 \pm 0.01$ & $0.4545 \pm 0.11$ \\
  & \cite{han2022g} & $0.3269 \pm 0.10$ & $0.8562 \pm 0.02$ & $0.6416 \pm 0.08$ & $0.6550 \pm 0.07$ & $\bm{0.8763 \pm 0.01}$ & $0.8711 \pm 0.01$ \\
  \bottomrule
  \end{tabular}
\end{table*}

\begin{table*}[!ht]
\centering\small
  \caption{
  Symmetric mean squared error (MSE$_{\mathrm{sym}}$) for graphon estimation methods for graphon estimation methods for the two graphons in Figure \ref{fig:TwoUnusualGraphons}. Values are reported as mean $\pm$ standard deviation over 10 independent trials. 
  Lower values are better. Best results are in bold. }
  \label{tab:ce_mse_sym_unusual}
  \begin{tabular}{clcccccc}
  \toprule
  & \textbf{Graphon} & \textbf{IGNR} & \textbf{SIGL} & \textbf{JGS} & \textbf{JGS-smooth} & \textbf{DCT} & \textbf{DFT} \\
  \midrule
  & \cite{janson2020graphon} & $0.0827 \pm 0.02$ & $0.0483 \pm 0.00$ & $0.0422 \pm 0.00$ & $\bm{0.0417 \pm 0.00}$ & $0.0422 \pm 0.00$ & $0.0426 \pm 0.00$ \\
  & \cite{han2022g} & $0.0906 \pm 0.01$ & $0.0220 \pm 0.00$ & $0.0554 \pm 0.01$ & $0.0554 \pm 0.01$ & $\bm{0.0180 \pm 0.00}$ & $0.0187 \pm 0.00$ \\
  \bottomrule
  \end{tabular}
\end{table*}

%% file: ref.bib
@inproceedings{sogan2026lowcomplexity,
title={Low-Complexity and Consistent Graphon Estimation from Multiple Networks},
author={Roland Boniface Sogan and Tabea Rebafka},
booktitle={The 29th International Conference on Artificial Intelligence and Statistics},
year={2026}
}

@InProceedings{xia2023ignr,
  title = 	 {Implicit Graphon Neural Representation},
  author =       {Xia, Xinyue and Mishne, Gal and Wang, Yusu},
  booktitle = 	 {Proceedings of The 26th International Conference on Artificial Intelligence and Statistics},
  pages = 	 {10619--10634},
  year = 	 {2023},
  volume = 	 {206},
  series = 	 {Proceedings of Machine Learning Research},
  month = 	 {25--27 Apr},
  publisher =    {PMLR}
}

@book{lovasz2012large,
  title={Large networks and graph limits},
  author={Lov{\'a}sz, L{\'a}szl{\'o}},
  volume={60},
  year={2012},
  series    = {American Mathematical Society Colloquium Publications},
  publisher={American Mathematical Society}
}

@article{aldous1981representations,
author  = {Aldous, David J.},
title   = {Representations for Partially Exchangeable Arrays of Random Variables},
journal = {Journal of Multivariate Analysis},
volume  = {11},
number  = {4},
pages   = {581--598},
year    = {1981}
}

@article{diaconis2008graph,
author  = {Diaconis, Persi and Janson, Svante},
title   = {Graph Limits and Exchangeable Random Graphs},
journal = {Rendiconti di Matematica e delle sue Applicazioni},
volume  = {28},
pages   = {33--61},
year    = {2008}
}

@article{borgs2010moments,
  title={Moments of two-variable functions and the uniqueness of graph limits},
  author={Borgs, Christian and Chayes, Jennifer and Lov{\'a}sz, L{\'a}szl{\'o}},
  journal={Geometric and functional analysis},
  volume={19},
  number={6},
  pages={1597--1619},
  year={2010},
  publisher={Springer}
}

@article{wolfe2013nonparametric,
author        = {Wolfe, Patrick J. and Olhede, Sofia C.},
title         = {Nonparametric Graphon Estimation},
journal       = {arXiv preprint arXiv:1309.5936},
year          = {2013},
eprint        = {1309.5936},
archivePrefix = {arXiv}
}

@inproceedings{chan2014consistent,
author    = {Chan, Stanley H. and Airoldi, Edoardo M.},
title     = {A Consistent Histogram Estimator for Exchangeable Graph Models},
booktitle = {Proceedings of the 31st International Conference on Machine Learning},
series    = {Proceedings of Machine Learning Research},
volume    = {32},
pages     = {208--216},
year      = {2014}
}

@article{gao2015rate,
author  = {Gao, Chao and Lu, Yu and Zhou, Harrison H.},
title   = {Rate-Optimal Graphon Estimation},
journal = {The Annals of Statistics},
volume  = {43},
number  = {6},
pages   = {2624--2652},
year    = {2015}
}

@article{klopp2017oracle,
  title={Oracle inequalities for network models and sparse graphon estimation},
  author={Klopp, Olga and Tsybakov, Alexandre B and Verzelen, Nicolas},
  year={2017}
}

@article{cooley1965algorithm,
  title={An algorithm for the machine calculation of complex Fourier series},
  author={Cooley, James W and Tukey, John W},
  journal={Mathematics of computation},
  volume={19},
  number={90},
  pages={297--301},
  year={1965}
}

@article{benyi2013sobolev,
  title={The Sobolev inequality on the torus revisited},
  author={B{\'e}nyi, {\'A}rp{\'a}d and Oh, Tadahiro},
  journal={Publ. Math. Debrecen},
  volume={83},
  number={3},
  pages={359--374},
  year={2013}
}

@article{chatterjee2015matrix,
  title={Matrix estimation by universal singular value thresholding},
  author={Chatterjee, Sourav},
  journal={The annals of statistics},
  pages={177--214},
  year={2015},
  publisher={JSTOR}
}

@article{janson2020graphon,
  title={A graphon counter example},
  author={Janson, Svante},
  journal={Discrete Mathematics},
  volume={343},
  number={6},
  pages={111836},
  year={2020},
  publisher={Elsevier}
}

@inproceedings{
  xu2019powerful,
  title={How Powerful are Graph Neural Networks?},
  author={Keyulu Xu and Weihua Hu and Jure Leskovec and Stefanie Jegelka},
  booktitle={International Conference on Learning Representations},
  year={2019},
}

@article{morris2020tudataset,
  title={Tudataset: A collection of benchmark datasets for learning with graphs},
  author={Morris, Christopher and Kriege, Nils M and Bause, Franka and Kersting, Kristian and Mutzel, Petra and Neumann, Marion},
  journal={arXiv preprint arXiv:2007.08663},
  year={2020}
}

@article{airoldi2013stochastic,
  title={{Stochastic blockmodel approximation of a graphon: Theory and consistent estimation}},
  author={Airoldi, Edo M and Costa, Thiago B and Chan, Stanley H},
  journal={Advances in Neural Information Processing Systems},
  volume={26},
  year={2013}
}

@article{zhang2017estimating,
  title={Estimating network edge probabilities by neighbourhood smoothing},
  author={Zhang, Yuan and Levina, Elizaveta and Zhu, Ji},
  journal={Biometrika},
  volume={104},
  number={4},
  pages={771--783},
  year={2017},
  publisher={Oxford University Press}
}

@InProceedings{pmlr-v258-azizpour25a,
  title = 	 {Scalable Implicit Graphon Learning},
  author =       {Azizpour, Ali and Zilberstein, Nicolas and Segarra, Santiago},
  booktitle = 	 {Proceedings of The 28th International Conference on Artificial Intelligence and Statistics},
  pages = 	 {3952--3960},
  year = 	 {2025},
  volume = 	 {258},
  series = 	 {Proceedings of Machine Learning Research},
  month = 	 {03--05 May},
  publisher =    {PMLR},
}

@inproceedings{ramezanpour2025a,
    title={A Few Moments Please: Scalable Graphon Learning via Moment Matching},
    author={Reza Ramezanpour and Victor M. Tenorio and Antonio G. Marques and Ashutosh Sabharwal and Santiago Segarra},
    booktitle={The Thirty-ninth Annual Conference on Neural Information Processing Systems},
    year={2025},
    url={https://openreview.net/forum?id=STKDn1LBam}
}

@inproceedings{fan2025lowrank,
    title={Low-Rank Graphon Learning for Networks},
    author={Xinyuan Fan and Feiyan Ma and Chenlei Leng and Weichi Wu},
    booktitle={The Thirty-ninth Annual Conference on Neural Information Processing Systems},
    year={2025},
    url={https://openreview.net/forum?id=1n5TJh3LEb}
}

@article{klopp2025low,
  title={Low-Rank Graphon Estimation: Theory and Applications to Graphon Games},
  author={Klopp, Olga and Noskov, Fedor},
  journal={arXiv preprint arXiv:2503.09299},
  year={2025}
}

@article{qiao2025unveiling,
  title={Unveiling the nature of graphs through quantum graphon learning},
  author={Qiao, Wenbo and Zhang, Peng and Zhao, Jiaming and Ran, Shi-Ju},
  journal={npj Quantum Information},
  volume={12},
  number={1},
  pages={8},
  year={2025},
  publisher={Nature Publishing Group UK London}
}

@article{ahmed1974discrete,
  title={Discrete cosine transform},
  author={Ahmed, Nasir and Natarajan, T\_ and Rao, Kamisetty R},
  journal={IEEE transactions on Computers},
  volume={100},
  number={1},
  pages={90--93},
  year={1974},
  publisher={IEEE}
}

@article{grebenkov2013geometrical,
  title={Geometrical structure of Laplacian eigenfunctions},
  author={Grebenkov, Denis S and Nguyen, B-T},
  journal={siam REVIEW},
  volume={55},
  number={4},
  pages={601--667},
  year={2013},
  publisher={SIAM}
}

@article{frieze1999quick,
  title={Quick approximation to matrices and applications},
  author={Frieze, Alan and Kannan, Ravi},
  journal={Combinatorica},
  volume={19},
  number={2},
  pages={175--220},
  year={1999},
  publisher={Springer}
}

@inproceedings{han2022g,
  title={{G-mixup: Graph data augmentation for graph classification}},
  author={Han, Xiaotian and Jiang, Zhimeng and Liu, Ninghao and Hu, Xia},
  booktitle={International conference on machine learning},
  pages={8230--8248},
  year={2022},
  organization={PMLR}
}

@inproceedings{xu2019gromov,
  title={Gromov-wasserstein learning for graph matching and node embedding},
  author={Xu, Hongteng and Luo, Dixin and Zha, Hongyuan and Duke, Lawrence Carin},
  booktitle={International conference on machine learning},
  pages={6932--6941},
  year={2019},
  organization={PMLR}
}

@inproceedings{sabanayagam2022graphon,
    title={Graphon based Clustering and Testing of Networks: Algorithms and Theory},
    author={Mahalakshmi Sabanayagam and Leena Chennuru Vankadara and Debarghya Ghoshdastidar},
    booktitle={International Conference on Learning Representations},
    year={2022},
    url={https://openreview.net/forum?id=sTNHCrIKDQc}
}

@article{sabanayagam2023analysis,
    title={Analysis of Convolutions, Non-linearity and Depth in Graph Neural Networks using Neural Tangent Kernel},
    author={Mahalakshmi Sabanayagam and Pascal Esser and Debarghya Ghoshdastidar},
    journal={Transactions on Machine Learning Research},
    issn={2835-8856},
    year={2023},
    url={https://openreview.net/forum?id=xgYgDEof29},
    note={}
}

@article{sischka2022based,
  title={EM-based smooth graphon estimation using MCMC and spline-based approaches},
  author={Sischka, Benjamin and Kauermann, G{\"o}ran},
  journal={Social Networks},
  volume={68},
  pages={279--295},
  year={2022},
  publisher={Elsevier}
}
